\documentclass[11pt]{article}
\usepackage[margin=1in]{geometry}
\usepackage[T1]{fontenc}
\usepackage[utf8]{inputenc}
\usepackage{amsmath,amsthm}
\usepackage{newtxtext,newtxmath}
\usepackage{microtype}
\usepackage{graphicx}
\usepackage{booktabs}
\usepackage{array}
\usepackage{placeins}
\usepackage{multirow}
\usepackage{xcolor}
\usepackage[numbers,sort&compress]{natbib}
\usepackage[colorlinks=true,linkcolor=blue!50!black,citecolor=blue!50!black,urlcolor=blue!50!black]{hyperref}
\usepackage[capitalise,noabbrev]{cleveref}
\usepackage{xurl}
\usepackage{adjustbox}
\usepackage{fontawesome5}
\usepackage{caption}
\usepackage{enumitem}
\setlist{nosep,leftmargin=*}

\newtheorem{theorem}{Theorem}
\newtheorem{proposition}{Proposition}
\newtheorem{corollary}{Corollary}
\theoremstyle{remark}

\theoremstyle{definition}

\title{Synthetic Corruptions Understate\\Class-Wise Conformal Failures under Real Shift}
\author{Nagasai Vegur \and Mohit Mahendra Bhasme}
\date{\today}

\begin{document}
\maketitle

\begin{abstract}
    Class-wise conformal prediction promises that a segmentation model's prediction sets contain the true class with a chosen probability for every class. The promise assumes that test images resemble the calibration images, and its robustness is usually checked with synthetic corruptions such as noise, blur or simulated fog. We ask whether such checks predict real shift, such as adverse weather, night and new countries, across convolutional and transformer models. They do not. Under real shift, coverage collapses for some classes while average coverage still looks acceptable, and at the same per-image error rate real shift costs far more class-wise coverage than synthetic corruption. Most of the extra error is a change in which classes the model confuses, often over whole regions, and it follows new scene content rather than image degradation. This points to a simple repair: calibrating on other real domains plus about twenty labelled target images brings class-wise coverage to within about three points of its target at the set size of an oracle. A one-sided bound explains what remains, and no assumption-free method can do much better with so few labels. The failure and the repair carry over to aerial land-cover images.
\end{abstract}
\section{Introduction}
\label{sec:intro}

A driving system can use prediction sets to decide when to hand over to a human or slow down: a pixel whose set contains both road and sidewalk is ambiguous, and a region of such pixels calls for caution. This is safe only if the sets contain the true class as often as promised for \emph{every class}. A model that is careful about the sky but misses pedestrians fails exactly where it matters. Class-wise (Mondrian) conformal prediction gives this guarantee for each class separately \citep{vovk2012conditional, sadinle2019least, angelopoulos2023conformal}, provided the test images resemble the calibration images. At night, in snow or in a city the model has never seen, they do not.

The standard test of robustness to such shift is a synthetic benchmark: the clean test set with blur, noise, fog or compression applied \citep{hendrycks2019benchmarking, kamann2020benchmarking}, and uncertainty under shift is likewise mostly evaluated on such corruptions \citep{ovadia2019can}. For segmentation, synthetic corruption ranks models by mean accuracy much as real adverse conditions do \citep{agnihotri2025synthetic}. A practitioner who sees class-wise coverage survive such a benchmark would reasonably expect it to survive deployment.

There are reasons to doubt this. In image classification, robustness gained on synthetic shifts transfers poorly to natural shifts \citep{taori2020measuring}, and average coverage can hide the failure of individual classes \citep{ding2023class, han2026label}. \citet{han2026label} show that, in classification, class-wise thresholds fail under shift and cannot be recovered without target labels. It remains open whether synthetic tests predict this failure, what causes it, and how few labels suffice to repair it when each label is a segmented image.

\begin{figure}[t]
	\centering
	\includegraphics[width=\linewidth]{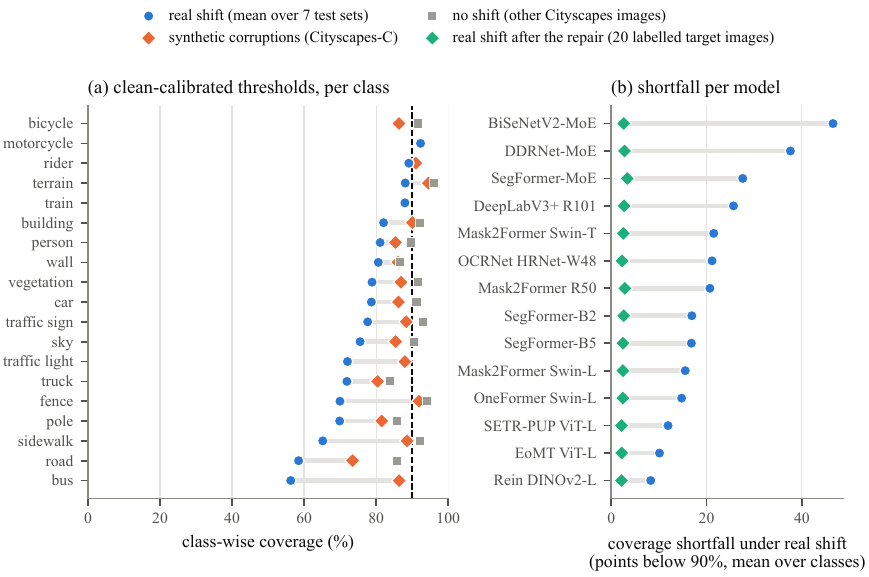}
	\caption{\textbf{Real shift breaks class-wise coverage far more than synthetic corruption does, and a few labelled
	target images bring it back near its target.} (a)~Coverage per class of class-wise conformal thresholds calibrated on clean
	Cityscapes (target 90\%, dashed) under real shift (mean over 7 test sets), synthetic corruption and no shift; mean
	over the 11 public models; a class is left out of a test set with fewer than
	200 of its pixels. (b)~Coverage shortfall under real shift for each model, with clean calibration (blue) and after
	the repair of \cref{sec:repair} with 20 labelled target images (green).}
	\label{fig:teaser}
\end{figure}

We measure it on 14 Cityscapes-trained segmentation models, from convolutional networks (CNNs) to mask-classification transformers with foundation backbones, under seven real shifts and under synthetic corruption. Synthetic corruption makes class-wise guarantees look far more robust than they are. \Cref{fig:teaser}(a) shows the pattern: after clean calibration, classes stay close to their 90\% target under corruption and fall far below it under real shift.

\paragraph{Our contributions.} We make three contributions.
\begin{itemize}
	\item \textbf{Synthetic tests understate the failure} (\cref{sec:what-breaks}). Under real shift, clean-calibrated class-wise thresholds keep average coverage near its target while individual classes fall far below it. Comparing images with the same error rate, real shift costs 4--11 points more class-wise coverage than synthetic corruption. A model that passes a corruption benchmark can still fail where it is deployed.
	\item \textbf{The cause is new scene content} (\cref{sec:why}). A changed class mix cannot break class-wise coverage on its own and accounts for a small part of the error increase. Most of the increase is a change in which classes are confused, often over whole regions, and it follows new scene content: new scenes create it, and corrupting familiar scenes does not. This is why corruptions, which change how a scene looks but not what is in it, miss the failure.
	\item \textbf{Other real domains and a few labels repair it} (\cref{sec:repair}). Calibrating on other real domains together with about 20 labelled target images brings class-wise coverage to within about 3 points of its target at the set size of an oracle, measured per pixel. With images as the unit, as the guarantee requires, it is 1.2 points short. On driving scenes no existing method with sets that small comes closer at the pixel level. A coverage bound explains the remaining shortfall, which is largest at night, and an impossibility result shows that efficient rules at this label budget must rest on some assumption about the other domains.
\end{itemize}

The findings replicate for models trained on a second source and under robustness checks. On aerial land-cover images from five continents the failure and the repair carry over. There, label-free reweighting does as well as the repair wherever other continents resemble the target, so target labels matter most where no other domain does (\cref{sec:generality}). Information about code for reproducing every result is available in \cref{app:repro}.
\section{Related work}
\label{sec:related}

Our work sits between conformal prediction under shift and robustness benchmarking for segmentation: we ask how a class-wise guarantee behaves under real rather than synthetic shift, why, and how few labels bring it back.

\subsection{Conformal prediction and class-conditional coverage}

Split conformal prediction \citep{vovk2005algorithmic, lei2018distribution, angelopoulos2023conformal} calibrates a threshold on held-out scores so that prediction sets contain the true label with probability at least $1-\alpha$ under exchangeability. Class-conditional (Mondrian) conformal prediction \citep{vovk2012conditional} calibrates one threshold per class and with the score $1-p(y\mid x)$ it yields the least ambiguous sets with class-wise coverage \citep{sadinle2019least}. Adaptive scores \citep{romano2020classification, angelopoulos2020uncertainty} trade set size for better conditional behaviour, and clustered conformal \citep{ding2023class} shares thresholds across classes with similar score distributions. When rare classes make class-wise coverage too costly, macro-coverage asks for coverage on average over classes instead \citep{ding2026conformal, bhattacharyya2026conformal}. Conformal risk control \citep{angelopoulos2024conformal} extends the guarantee to bounded monotone losses, which we use with images as the exchangeable unit. For segmentation, conformal methods have been applied per pixel or per image \citep{mossina2024conformal}. Because the pixels of one image are correlated, Kandinsky calibration pools scores over pixel locations with similar score distributions, so that few calibration images suffice \citep{brunekreef2024kandinsky}, and macro Mondrian risk control bounds the risk on average over groups of images \citep{combes2026macro}. These methods assume that test images resemble the calibration images.

\subsection{Conformal prediction under shift}
Weighted conformal prediction handles covariate shift with known likelihood ratios \citep{tibshirani2019conformal} and bounds the coverage loss by the total-variation distance otherwise \citep{barber2023conformal}. Under label shift, reweighting by estimated class priors restores coverage \citep{podkopaev2021distribution, lipton2018detecting}. Robust validation guards against all shifts within an $f$-divergence ball \citep{cauchois2024robust}. Calibration transfer moves labelled calibration to a new sensor or modality through paired unlabelled observations and corrects only a one-sided mismatch, after showing that label-free validity needs such structure \citep{doula2026conformal}. Multi-environment methods use several training domains to cover a new one, by taking the union of per-domain sets \citep{yang2026multi} or by resizing thresholds with quantiles across environments \citep{duchi2025predictive}. Synthetic-powered inference combines a few real labelled points with many synthetic ones \citep{bashari2026synthetic}. Few-shot conformal prediction borrows from auxiliary tasks to calibrate with a few target examples, assuming the target task is exchangeable with the auxiliary ones and covering on average over tasks \citep{fisch2021few}. We make no such assumption and instead bound the cost of a prior that looks easier than the target. Closest to us, \citet{han2026label} study class-conditional prediction sets under distribution shift in classification. They show that class-wise thresholds cannot be identified without target labels under unrestricted joint shift, prove label-complexity lower bounds, give a labelled procedure that holds for all classes at once, and observe that marginal coverage hides class-wise failure. \citet{sharma2026does} find the same hiding of class-wise failure for zero-shot vision-language classifiers, where class-wise thresholds from the source do not transfer and only target labels restore the worst classes. We ask whether synthetic benchmarks predict the failure, comparing real and synthetic shift at matched per-image error rate. Then we trace it to changed confusions that follow new scene content and we repair it with other real domains, under an explicit assumption whose cost a bound states, as their lower bounds say any method needs at this label budget. Our guarantees take images rather than pixels as the exchangeable unit, and pixel-level coverage is a descriptive measure.

\subsection{Uncertainty and robustness of segmentation under shift}
Segmentation uncertainty has been studied through Bayesian approximations \citep{kendall2017uncertainties}, ensembles \citep{lakshminarayanan2017simple} and calibration \citep{guo2017calibration, ding2021local}. \citet{de2023reliability} benchmark the reliability of segmentation models under real shift, including calibration and out-of-distribution detection. Robustness benchmarks apply synthetic corruptions to segmentation datasets \citep{hendrycks2019benchmarking, kamann2020benchmarking, michaelis2019benchmarking}, and adverse-condition datasets provide real shift \citep{sakaridis2021acdc, yu2020bdd100k, varma2019idd, neuhold2017mapillary}. \citet{agnihotri2025synthetic} find that synthetic corruptions rank segmentation models by mean accuracy much as real adverse conditions do. In classification, accuracy under natural shift is often linear in in-distribution accuracy \citep{recht2019imagenet, taori2020measuring, miller2021accuracy}. We show that class-wise uncertainty behaves differently: what holds under synthetic corruption breaks under real shift.
\section{Setup}
\label{sec:setup}

\paragraph{Models.} We use 14 models trained on Cityscapes \citep{cordts2016cityscapes} (\cref{tab:models}). Eleven are public checkpoints that span the main design families: CNN pixel classifiers (DeepLabV3+ \citep{chen2018encoder}, OCRNet \citep{yuan2020object}), transformer pixel classifiers (SETR \citep{zheng2021rethinking}, SegFormer-B2 and B5 \citep{xie2021segformer}), and mask-classification models (Mask2Former with R50, Swin-T and Swin-L backbones \citep{cheng2022masked}, OneFormer \citep{jain2023oneformer}, EoMT \citep{kerssies2025your}, and Rein on a DINOv2 backbone \citep{wei2024stronger}). We call them the \emph{public models}. The other three are sparse mixture-of-experts versions of BiSeNetV2 \citep{yu2021bisenet}, DDRNet \citep{hong2021deep} and SegFormer that we trained ourselves \citep{pavlitska2026design}. They are weaker, and we say so where they behave differently.

\paragraph{Shift.} Calibration data are clean Cityscapes validation images 0--249. \emph{Real shift} consists of seven test sets: ACDC fog, night, rain and snow \citep{sakaridis2021acdc} (150 images each), and 600 images each of BDD100K \citep{yu2020bdd100k}, Mapillary Vistas \citep{neuhold2017mapillary} and IDD \citep{varma2019idd}, all mapped to the 19 Cityscapes classes. \emph{Synthetic shift} is the Cityscapes-C corruptions \citep{hendrycks2019benchmarking} brightness, contrast, defocus blur, fog and JPEG compression at severity 3 on Cityscapes validation images 250--399, pooled. Gaussian and shot noise destroy several of these models and are left out of the pool (\cref{app:failure-other}). Together these are seven of 15 Cityscapes-C corruptions. The other eight (impulse noise, glass, motion and zoom blur, snow, frost, elastic transform and pixelate) are not used. Snow and frost paste new elements into the scene, so they would mix new content into the synthetic side of a comparison that separates content from appearance. Foggy Cityscapes \citep{sakaridis2018semantic} adds physically rendered fog to Cityscapes scenes, and IDD-C applies the Cityscapes-C corruptions to IDD images. The \emph{no-shift control} is the uncorrupted Cityscapes images 250--399, from other cities than the calibration images. Images are processed at $512\times 1024$. For every image we store the model output at about 500 labelled pixels drawn uniformly at random (the same pixels for every model) and confusion counts over all of its labelled pixels.

\paragraph{Class-wise conformal prediction.} The score of class $k$ at a pixel with softmax output $p$ is $s_k=1-p_k$, and the prediction set is $C(x) = \{k : s_k \le q_k \}$ \citep{sadinle2019least}. Class-wise split conformal prediction \citep{vovk2012conditional} sets $q_k$ to the $\lceil (n_k+1)(1-
\alpha)\rceil$-th smallest score of the $n_k$ calibration pixels of class $k$. We use $\alpha = 0.1$, a $90\%$ target for every class. Pixels of one image are correlated, so pixel-level coverage is a descriptive measure. The guarantee holds with images as the unit, which \cref{sec:repair} treats as well.

\paragraph{Measures.} For each class with at least 200 test pixels in a test set, \emph{coverage} is the share of its pixels whose true class is in the set. The \emph{coverage shortfall} is $\max(0,90-\text{coverage})$ in percentage points, averaged over classes. It counts only coverage below the target, whereas the CovGap of \citet{ding2023class} also counts coverage above it and is reported in \cref{tab:repair-full}. Coverage on a finite test set scatters around its target, so even a valid method shows a small shortfall. Random splits of the clean images put this chance level at 1.5 points at the pixel level and 0.7 at the image level for a test set of 150 images (\cref{app:validity}). We also report the mean set size, and the \emph{oracle}, which calibrates class-wise thresholds on the test pixels themselves, as a reference for set size. The \emph{matched comparison} compares real and synthetic shift at equal difficulty: images are binned by their per-image error rate (bins of width 0.05), equal numbers of images are drawn from both sides in every bin, and a statistic is compared on the two matched sets over 200 draws, with the 2.5th to 97.5th percentile of the difference as its interval (details in \cref{app:matched}). A real test set enters a model's mean only if at least 20 of its images can be matched. All seven do in every model, but for ACDC night only 15--82\% of the images find a match at severity 3, so \cref{sec:generality} repeats the comparison with all five severities. Matching on error rate conditions on an outcome of the shift: it asks how coverage differs at equal difficulty, not what makes an image difficult. The 14 models share training data, so agreement across them shows consistency rather than independent replication. Unless stated otherwise, numbers are means over models, over the seven real test sets and over label draws, and a claim holds in every model. Counts are given for exceptions.
\section{What breaks: synthetic tests understate class-wise failure}
\label{sec:what-breaks}

This section asks whether a class-wise guarantee that survives synthetic corruption also survives real shift. It does not: real shift breaks individual classes, and it costs more coverage than corruption even when the images are equally hard.

\subsection{Average coverage hides class failures}

Without shift, class-wise thresholds calibrated on clean Cityscapes keep their promise. Over random splits of the clean images every class averages at least $90\%$ coverage at the image level, and the no-shift control falls 1.5 points short, the amount chance alone produces on a test set of its size (\cref{app:validity}). Synthetic corruption does cost coverage, as \citet{han2026label} also find for CIFAR-100-C, and road loses most under pooled Cityscapes-C (\cref{fig:teaser}a), but far less than real shift, which breaks individual classes. In 10 of 11 public models at least five classes fall more than 10 points below the target, and the average shortfall of a public model ranges from 8 to 26 points (28 to 47 for the three mixture-of-experts models).

The failure is concentrated in a few classes. Road keeps only 42--50\% coverage in rain, snow, night and BDD100K, and sky at night keeps 3\%. Sidewalk and vegetation at night also fall far below the target. Average coverage hides this: a single threshold for all classes, calibrated on 20 target images, reaches about 90\% over all pixels while the classes fall 10 to 19 points short on average.

\begin{figure}[t]
	\centering
	\includegraphics[width=\linewidth]{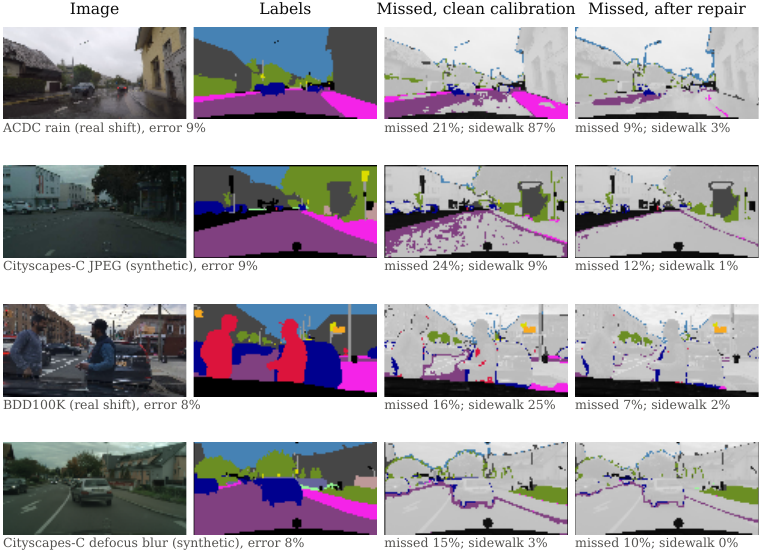}
	\caption{\textbf{At the same error rate, real shift misses whole classes and synthetic corruption does not.}
	SegFormer-B5. Columns 3 and 4: pixels whose true class is outside its class-wise prediction set, in the colour of
	that class, with clean-calibrated thresholds and after the repair (20 labelled target images). Each real-shift
	image (rows 1 and 3) is paired with the Cityscapes-C image of closest error rate (rows 2 and 4). Below each panel:
	share of labelled pixels missed, and of sidewalk pixels missed. Sidewalk is the class with the largest matched
	coverage loss for this model; the selection rule is in \cref{app:qualitative}.}
	\label{fig:qualitative}
\end{figure}

\cref{fig:qualitative} shows the failure on single images. A real-shift image and a synthetic image with the same error rate miss about the same share of their pixels, but on the real image whole classes fall outside their sets: 87\% and 25\% of the sidewalk on the two real images against 9\% and 3\% on their synthetic partners. The last column shows the same images after the repair of \cref{sec:repair}.

\subsection{At the same error rate, real shift costs more}

\begin{figure}[t]
	\centering
	\begin{minipage}[t]{0.49\linewidth}
		\centering
		\includegraphics[width=\linewidth]{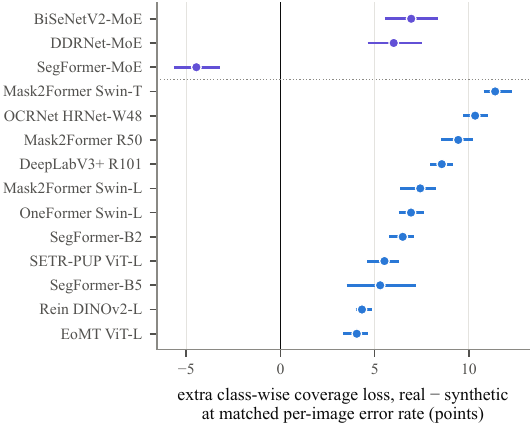}
		\caption{\textbf{Real shift costs more class-wise coverage at the same error rate.} Extra coverage loss
		(points), real minus synthetic, on images matched by per-image error rate; mean over real test sets and 200
		matched draws, with 95\% intervals. Below the dotted line: the 11 public models; above it: the three
		mixture-of-experts models.}
		\label{fig:matched}
	\end{minipage}\hfill
	\begin{minipage}[t]{0.49\linewidth}
		\centering
		\includegraphics[width=\linewidth]{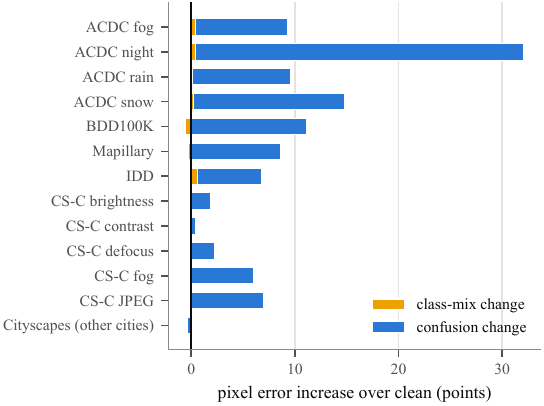}
		\caption{\textbf{The error increase under real shift is a change of confusions.} Pixel error increase over
		clean Cityscapes, split into the part explained by the target's class mix under the source confusions (yellow,
		barely visible) and the part from changed confusions (blue). Mean over 14 models.}
		\label{fig:decomposition}
	\end{minipage}
\end{figure}

Real test sets are harder than the corruptions, so part of the gap in \cref{fig:teaser}a is simply more error. The matched comparison removes this difference by comparing images. Averaged over whole test sets, real and synthetic shift of the same average error lose about the same coverage, so a benchmark run at exactly the right severity would predict the average loss (\cref{app:test-set-averages}). It would still miss where the loss falls: a corruption degrades every image alike, while real shift makes some images far harder than others, and the error rate of a new domain is unknown before it is labelled. At equal per-image error rate, real shift costs 4.1 to 11.4 points more class-wise coverage than synthetic corruption in 13 of 14 models, including every public model (\cref{fig:matched}). The exception is the sparse SegFormer mixture-of-experts model. Intervals that also resample the calibration and test images are about twice as wide and stay above zero in the same 13 models (\cref{app:matched}). So the extra loss under real shift does not come from real images simply being harder.

The gap arises because, within an error-rate bin, the errors of real shift fall on fewer classes (\cref{app:cause}), and the shortfall weighs every class equally: the same number of wrong pixels costs more class-wise coverage when it is concentrated in a few classes. The gap holds at 80\% and 95\% targets, without ACDC night (positive in the same 13 models) and with all five corruption severities pooled, which matches far more night images ($+3.3$ to $+7.2$, 12 of 14 models), and it is larger at full resolution (\cref{sec:generality}). A corruption benchmark cannot stand in for real shift when the guarantee is class-wise.

\section{Why: real shift changes which classes are confused}
\label{sec:why}

A shifted test set can differ from the calibration data in which classes appear (its class mix) or in how each class looks to the model. This section shows that the class-wise failure comes from the second: specific confusions grow, often over whole regions, and they grow with new scene content.

\subsection{A changed class mix alone cannot explain the failure}

\begin{proposition}[Label shift preserves class-wise coverage]
\label{prop:class-mix}
If $P_t(x\mid y)=P_s(x\mid y)$ for all classes $y$, then $P_t(s_k\le q\mid y=k)=P_s(s_k\le q\mid y=k)$ for every
class $k$ and threshold $q$, so source-calibrated class-wise thresholds keep their coverage.
\end{proposition}
\begin{proof}
The score $s_k$ is a function of the input, so its distribution given $y=k$ depends only on $P_t(x\mid y=k)=P_s(x\mid y=k)$.
\end{proof}

\noindent \citet{han2026label} make the same observation for classification. Reweighting by class priors \citep{podkopaev2021distribution} can therefore fix marginal coverage under label shift but cannot fix a class-wise failure. A class-wise loss measures a change of $P(x\mid y)$, which for a fixed model shows up as a change in how it confuses classes. In segmentation, $y$ is the label of one pixel, while its score depends on the whole image, so $x$ is everything the model sees around that pixel. A new scene can therefore change $P(x\mid y)$ for a pixel that itself looks the same, through what surrounds it.

We measure how much of the error increase each part explains. Let $C_s(\hat y\mid y)$ be the source confusion matrix
and $\pi_t$ the target's class mix, both from confusion counts over all labelled pixels. The joint $\pi_t(y)\,C_s(\hat y\mid y)$ keeps the
source confusions and swaps in the target mix. Its error $e_{\text{mix}}=\sum_y\pi_t(y)\sum_{\hat y \neq y}C_s(\hat y \mid y)$, splits the error increase into two parts:
\begin{equation}
	e_t-e_s=\underbrace{(e_{\text{mix}}-e_s)}_{\text{class-mix change}}
	+\underbrace{(e_t-e_{\text{mix}})}_{\text{confusion change}}.
	\label{eq:decomposition}
\end{equation}
In every real test set the class-mix change is small (at most 0.3 points of error for the median public model),
while the confusion change adds 1.6 to 27 points (\cref{fig:decomposition}). Confusion change carries most of the
error increase: at least 90\% of it in 10 of 14 models, and less only where the error barely rises or in fog. The class-mix term counts only the direct effect of reweighting classes under the source confusions. Any effect that new surroundings have on the confusions falls into the confusion change, which is where \cref{prop:class-mix} places it. For
models trained on a second source the class mix matters more, up to 1--2 points at night (\cref{sec:generality}).

\subsection{Specific confusions grow}

\begin{figure}[t]
	\centering
	\includegraphics[width=\linewidth]{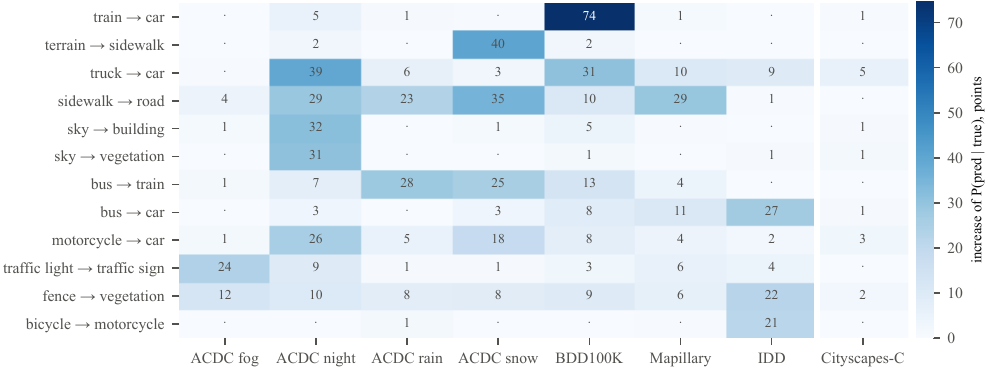}
	\caption{\textbf{Real shift makes specific confusions grow.} Increase of $P(\hat y\mid y)$ (predicted given true class) over clean Cityscapes, in
	percentage points, for the twelve true$\to$predicted pairs with the largest increase in any real test set; mean
	over the 11 public models. Right column: pooled Cityscapes-C. Dots mark changes below 0.5 points.}
	\label{fig:confusion}
\end{figure}

\cref{fig:confusion} lists the confusions that grow most, and they are specific to each test set. Night turns sky into building and vegetation, and trucks into cars. Snow turns terrain into sidewalk and sidewalk into road, and rain turns buses into trains. BDD100K turns trains and trucks into cars, Mapillary sidewalk into road and IDD buses into cars and bicycles into motorcycles. Cityscapes-C changes each of these confusions by a few points at most. In every real test set the five largest increases, out of 342 class pairs, hold 28--46\% of all growth in confusion, which is why the coverage loss sits in a few classes.

\subsection{The errors follow new scene content}

Real shift mixes two things that synthetic corruption keeps apart: new scene content, such as other road layouts, vehicles and vegetation, and image degradation, such as weather, darkness and sensor noise. To separate them we look at how errors are arranged. Call a predicted segment (a connected region of one predicted class with at least 100 labelled pixels, computed on every pixel of the $512\times 1024$ predictions and labels) \emph{wholly wrong} if more than half of its labelled pixels are wrong, and call the share of wrong pixels that lie in wholly wrong segments the \emph{wrong-region} share.

\begin{figure}[t]
	\centering
	\includegraphics[width=\linewidth]{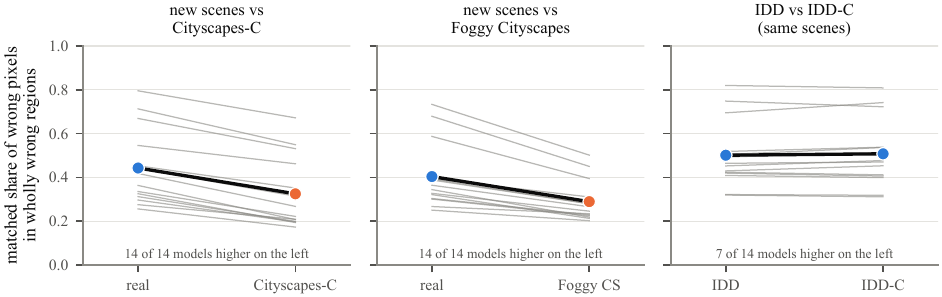}
	\caption{\textbf{Whole-region errors follow new scene content.} Share of wrong pixels that lie in wholly wrong
	predicted regions, on images matched by per-image error rate. Grey lines: individual models; coloured: mean over
	14 models. Real shift exceeds Cityscapes-C and Foggy Cityscapes in every model; the same new scenes with and
	without corruption (IDD and IDD-C) are equal.}
	\label{fig:regions}
\end{figure}

At matched per-image error rate the wrong-region share is higher under real shift than under Cityscapes-C (0.44 against 0.33) and Foggy Cityscapes (0.40 against 0.29), in every model (\cref{fig:regions}). Under real shift the model more often reads a whole object or region as another class.

IDD and IDD-C separate the two factors: both contain the same new scenes, and IDD-C adds the corruptions. Their wrong-region shares are the same (0.50 and 0.51), and Cityscapes-C, the corrupted familiar scenes, has a much lower share (0.33). Real shift stays higher in every model with minimum segment sizes of 25, 50 or 400 pixels, and for pixel classifiers and mask-classification models alike. Counted on wholly wrong ground-truth regions, which do not depend on how predictions fragment, the difference is smaller but has the same sign in 11 of 14 models, and the class-level share of error shows the same pattern (\cref{app:cause}). The evidence thus points to new scenes creating region-level errors. At equal error rate, degradation neither creates nor removes them, though IDD and IDD-C are the only pair that holds the scene content fixed.

\section{Repair: other real domains plus a few labels repair coverage}
\label{sec:repair}

\cref{sec:why} tells us what calibration data must provide: confusions like the target's. Clean data do not provide them, and synthetic corruptions barely change confusions. Other real domains change confusions in ways that partly resemble the target's, and a few labelled images supply the rest.

\subsection{Method}

For a target test set $t$, the \emph{prior} is the clean calibration set together with every other real test set, with the target itself left out. For class $k$, let $S_k^{\text{prior}}$ be the scores of its $N_k$ prior pixels and $S^{\text{lab}}_k$ the scores of its $M_k$ pixels in $m$ labelled target images. The prior counts as $n_0$ target pixels: each prior pixel gets weight $n_0/N_k$ and each labelled target pixel weight 1. With $V_k = n_0 + M_k$, the threshold is the weighted quantile

\begin{equation}
	\hat q_k=\inf\Big\{q:\ \tfrac{1}{V_k}\Big(\tfrac{n_0}{N_k}\,\big|\{s\in S^{\text{prior}}_k: s\le q\}\big|
	+\big|\{s\in S^{\text{lab}}_k: s\le q\}\big|\Big)\ \ge\ (1-\alpha)\tfrac{V_k+1}{V_k}\Big\}.
	\label{eq:repair}
\end{equation}

With $n_0=0$ this is class-wise conformal prediction on the labelled target images (a class with fewer than 9 labelled pixels then has no finite threshold, and the \emph{target labels only} baseline uses the clean threshold for it), with $M_k=0$ it is the prior
alone, and with $n_0=N_k$ it pools all real data with equal weight. The weight $n_0$ sets how much the other domains
are trusted. We choose one weight per target from $\{10,25,50,100,200,400\}$ by two-fold cross-fitting on the
labelled images (details and a per-class variant in \cref{app:weight}).

\paragraph{Images as the unit.}
Conformal guarantees need exchangeable units, and in segmentation these are images, not pixels. The image-level
version uses class-wise conformal risk control \citep{angelopoulos2024conformal}. The loss of image $i$ for class $k$
at threshold $\theta$ is the share of its class-$k$ pixels with score above $\theta$, written $\ell_i(\theta)$. The
prior enters as a fixed risk curve $R_G$, the mean loss over the prior images that contain class $k$ (each image weighs the same, so larger domains count more), worth $W=20$ images ($W$ counts
images as $n_0$ counts pixels; each says how many target units the prior is worth). $W$ is fixed, not tuned, in every image-level result:
\begin{equation}
	\hat\theta_k=\inf\Big\{\theta:\ \frac{W R_G(\theta)+\sum_{i\le r}\ell_i(\theta)+1}{W+r+1}\le\alpha\Big\},
	\label{eq:crc}
\end{equation}
where $r$ is the number of labelled images that contain class $k$. With $W=0$ there is no finite threshold for a class in fewer than 9 labelled images (\cref{cor:impossible}), and the target-only baseline then uses the clean threshold. The theory of \cref{sec:limits} covers this
version. The pixel-level version is easier to compare with other methods. For the methods run at both levels, clean
calibration, target labels and the repair, the two levels rank them the same way (\cref{tab:repair}).

\begin{table}[t]
	\centering\small
	\caption{\textbf{No method is both closer to 90\% and has smaller sets than the repair.} 20
	labelled target images, real shift, mean over 14 models, seven test sets and 50 label draws (20 at the image level
	and for synthetic-powered inference). Shortfall: points below 90\%, mean over classes. Classes $>$10 below: classes
	more than 10 points below 90\%. Methods that use labels use the same 20 images. All methods, ablations and the CovGap of
	\citet{ding2023class} are in \cref{tab:repair-full}.}
	\label{tab:repair}
	\begin{adjustbox}{max width=\linewidth}\begin{tabular}{llrrrrr}
\toprule
 & & \multicolumn{3}{c}{Pixel level} & \multicolumn{2}{c}{Image level} \\
\cmidrule(lr){3-5}\cmidrule(lr){6-7}
 & Method & Shortfall & Classes $>$10 below & Set size & Shortfall & Set size \\
\midrule
\multicolumn{7}{l}{\emph{Simplest baselines}} \\
 & Clean calibration (no adaptation) & 21.1 & 8.1 & 1.25 & 18.4 & 2.68 \\
 & Target labels only & 5.2 & 2.2 & 2.88 & 6.2 & 3.87 \\
 & Other real domains only (no labels) & 5.7 & 2.4 & 2.75 & -- & -- \\
 & All real data pooled with equal weight & 5.6 & 2.3 & 2.75 & -- & -- \\
 & Temperature scaling, then clean calibration & 22.3 & 8.3 & 1.19 & -- & -- \\
 & One threshold for all classes, on target labels & 16.0 & 6.5 & 2.30 & -- & -- \\
\multicolumn{7}{l}{\emph{Existing methods}} \\
 & Clustered conformal \citep{ding2023class} & 6.2 & 2.8 & 3.30 & -- & -- \\
 & Multi-environment resizing \citep{duchi2025predictive} & 5.2 & 2.0 & 4.39 & -- & -- \\
 & Union over domains \citep{yang2026multi} & 2.0 & 0.7 & 6.03 & -- & -- \\
 & Weighted conformal on other real domains \citep{tibshirani2019conformal} & 3.7 & 1.8 & 3.44 & -- & -- \\
 & Synthetic-powered inference \citep{bashari2026synthetic} & 3.5 & -- & 5.97 & -- & -- \\
 & Labelled audit \citep{han2026label} & 0.8 & 0.3 & 11.24 & -- & -- \\
\multicolumn{7}{l}{\emph{Ours}} \\
 & \textbf{Repair}: other real domains + target labels & 2.6 & 1.0 & 3.17 & 1.2 & 3.63 \\
\multicolumn{7}{l}{\emph{Reference}} \\
 & Oracle (calibrated on the test pixels) & 0.0 & 0.0 & 3.26 & 0.0 & 3.96 \\
\bottomrule
\end{tabular}\end{adjustbox}
\end{table}

\subsection{The repair comes close to 90\% at the oracle's set size}
\label{sec:repair-results}

With 20 labelled target images the repair falls 2.6 points short of 90\%, against 21.1 for clean calibration, at a
mean set size of 3.17 against the oracle's 3.26 (\cref{tab:repair}). The per-model shortfall ranges from 2.2 to 3.4
(\cref{fig:teaser}b), without shift it is at most 0.5, and at the image level it is 1.2. Sets grow from the 1.25
classes of clean calibration to about 3 classes, which is the size the oracle needs on these targets: the clean sets
are small because they are wrong. The weaker mixture-of-experts models raise the 14-model means: over the 11 public models alone, clean calibration is 16.7 points short and the repair 2.5, at sets of 1.85 classes against the oracle's 2.04. The repair thus recovers most of the lost coverage without paying for it in set size.

The simplest baselines show what each ingredient adds. Target labels alone fall 5.2 points short, because 20 images
hold too few pixels of rare classes. The other domains alone fall 5.7 points short, because no other domain confuses
classes quite like the target. Pooling all real data with equal weight falls 5.6 points short, about as far as
the other domains alone, because the much larger prior swamps the target labels. The prior must also come from real shift: at the weights cross-fitting selects, a clean or a
synthetic prior leaves about 1.3 times the shortfall of the real one even when a stricter level makes its sets as
large (\cref{tab:prior-equal-size}). Leaving the target's whole dataset out of the prior barely changes the result: 3.0 against 2.9 points
short at weight 25 (\cref{tab:repair-full}), and 2.66 against 2.58 on the four ACDC targets at the cross-fitted weight, so the prior does not rely on near-copies of the target. Both ingredients are needed: the labels supply the target's own confusions, and the other real domains supply enough pixels of every class.

Published methods either stay further from 90\% or need much larger sets. Temperature scaling cannot change which
classes are confused, and clustered conformal, multi-environment resizing and synthetic-powered inference fall
further short than the repair. Weighted conformal prediction \citep{tibshirani2019conformal} reweights the other
domains towards the target with a domain classifier on the model's outputs and needs no labels. It falls 3.7 points
short with sets larger than the oracle's, and 6.9 at night, because reweighting can only emphasise confusions that the
calibration data already contain. The union over domains and the labelled audit of \citet{han2026label} come closer to
90\%, but with sets about twice and 3.5 times the oracle's, and at night, where no other domain resembles the
target, the union falls more than twice as far short as the repair. With images as the unit, as its guarantee requires, the
audit returns the full set for every class at these budgets (\cref{app:audit}). None of these methods combines the repair's shortfall with sets as small as the oracle's.

\begin{figure}[t]
	\centering
	\includegraphics[width=\linewidth]{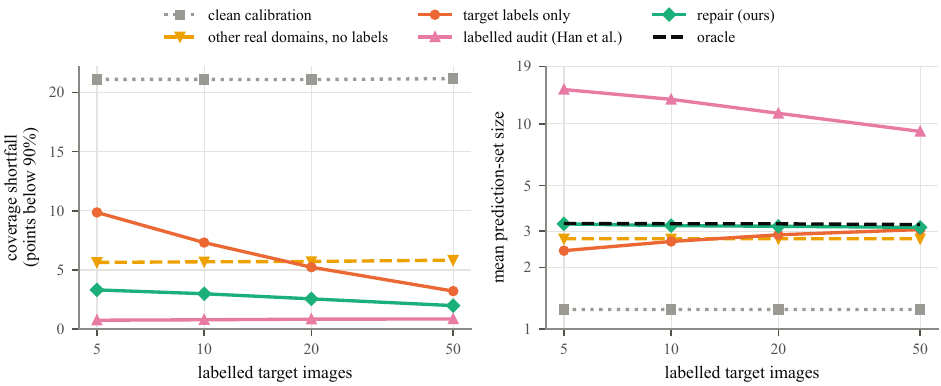}
	\caption{\textbf{The repair needs far fewer labels than target labels alone.} Coverage shortfall (left) and mean
	set size (right, log scale) against the number of labelled target images; real shift, pixel level, mean over 14
	models. The repair stays close to the oracle's set size at every budget.}
	\label{fig:budget}
\end{figure}

\cref{fig:budget} varies the label budget. The repair stays ahead of target labels alone at every budget from 5 to 50
images. With 50 labelled images, target labels alone are still further from 90\% than the repair with 10. The repair
is also the steadier of the two across label draws: on a given model and test set, one draw in ten falls more than
3.8 points short, against 8.0 for target labels alone (\cref{app:spread}).

\subsection{What remains, and why no assumption-free method closes it}
\label{sec:limits}
The following bound holds without any assumption about how the other domains relate to the target.

\begin{theorem}[Coverage under prior-target discrepancy]
\label{thm:bound}
Fix class $k$ and condition on the number $r$ of labelled images that contain it. Let these images and a test image that contains class $k$ 
be exchangeable, let $R_G$ and $W$ be fixed independently of them,
and let $\lambda=W/(W+r+1)$. Then
\[
\mathbb{E}\big[\ell_{r+1}(\hat\theta)\big]\ \le\ \alpha+\lambda\,\mathbb{E}\Big[\big(\hat R_{r+1}(\tilde\theta)-R_G(\tilde\theta)\big)^+\Big],
\]
where $\hat R_{r+1}$ is the mean loss of the $r+1$ target images and $\tilde\theta$ is the threshold of
\cref{eq:crc} with the test image's loss in place of the $+1$.
\end{theorem}

\noindent The proof (\cref{app:proofs}) adapts the argument of conformal risk control. Only a one-sided gap enters: a
prior domain that looks \emph{harder} than the target at the threshold costs set size, not coverage, and one that
looks \emph{easier} costs coverage in proportion to its weight. If the prior is no easier than the target, the
guarantee is exact. This is a one-sided analogue of the total-variation bound of \citet{barber2023conformal}. The
gap term depends on the unseen test image, so the bound explains failures rather than certifying against them. On
the 14 models it held in 99.9\% of class-test set pairs, ranked class-wise failures with rank correlation 0.91, and was
about 4 points conservative (\cref{app:bound-check}). It predicts that the hardest target, night, should receive a smaller prior weight, because every
other domain looks easier: cross-fitting chooses a smaller pixel-level weight $n_0$ for night in 13 of 14 models, and night is where the repair stays furthest from 90\%. The theorem covers a fixed weight, as used at the image level. Choosing the pixel-level weight from the same labelled images is a heuristic on top of it. The weight also caps what a wrong prior can cost, and the cap can be reached to within $1/(r+1)$.

\begin{proposition}[The cost of a wrong prior]
\label{prop:worst}
Under the assumptions of \cref{thm:bound}, with $r\ge1$, for every prior,
$\mathbb{E}\big[\ell_{r+1}(\hat\theta)\big]\le\alpha\,(W+r+1)/(r+1)$. Conversely, if $1\le\alpha(W+r+1)\le r+1$, there
is a target and a prior for which $\mathbb{E}\big[\ell_{r+1}(\hat\theta)\big]=(\alpha(W+r+1)-1)/r$, which lies within
$1/(r+1)$ of this cap and within $(1-\lambda-\alpha)/r=\big(r+1-\alpha(W+r+1)\big)/\big(r(W+r+1)\big)\le1/(W+r+1)$  of the bound of \cref{thm:bound}.
\end{proposition}

\noindent The excess over $\alpha$ is at most $\alpha W/(r+1)$: a prior worth as many images as are labelled can at most
double the expected miss rate, and the excess shrinks as labels accumulate. The cap depends on how many labelled
images contain the class. At $W=20$ it is 19.5\% for a class in all 20 labelled images and 43\% for a class in 5, the
rare-class regime of \cref{cor:impossible}. The construction reaches 15.5\% at $W=r=20$, so the factor $\lambda$ in
\cref{thm:bound} describes what a prior can cost, not only a loose worst case (proof in \cref{app:proofs}).

\begin{corollary}[No efficient assumption-free rule at small budgets]
\label{cor:impossible}
If nothing is assumed about how the prior relates to the target, a rule that guarantees class-wise image-level risk
at most $\alpha$ for every exchangeable target must output the full label set for any class present in fewer than
$\lceil 1/\alpha\rceil-1$ labelled images (9 at $\alpha=0.1$).
\end{corollary}

\noindent This is the segmentation form of the finite-threshold boundary of \citet{han2026label}
(\cref{app:proofs}). At 20 labelled images, 41\% of class-test set pairs have fewer than 9 labelled images that
contain the class. Road, building, vegetation and sky are never affected; traffic lights, signs, persons and buses
almost always are. Any method with small sets at 20 labelled images therefore rests on an assumption about the other
domains, and \cref{thm:bound} states the one the repair makes and what it costs when it fails.

A practitioner who wants a safeguard against the gap can estimate it: a gap-adjusted variant that estimates the
gap from half of the labels and adds a margin meets the target at the image level in every model, at sets about
1.8 times larger. Its margin rests on a normal approximation, so it is a safeguard rather than a finite-sample
certificate (\cref{app:certified}).

\section{Generality: a second source, a second domain and robustness checks}
\label{sec:generality}

This section tests whether the findings depend on the training source, on driving scenes or on choices in our setup. The findings hold under each of these tests.

\cref{tab:robustness} tests explanations that would undermine the three findings. The most important is a second training source. We take three public models trained on Mapillary Vistas, calibrate them on clean Mapillary and treat Cityscapes, ACDC, BDD100K and IDD as real shift. Class-wise coverage again falls much further under real than under synthetic shift, the matched gap is positive in all three models, and the repair is 2.2 to 2.4 points short (\cref{tab:second-source}). The class mix plays a larger role from this source, up to 1--2 points of error at night, while confusion change still carries most of the increase (0.80 to 0.93 of it). A second check uses ACDC alone, which was labelled with the Cityscapes protocol and classes, to rule out label-mapping artefacts: the effect is, if anything, stronger there (\cref{tab:protocol}).

A second domain tests whether the findings are specific to driving. OpenEarthMap \citep{xia2023openearthmap} holds aerial land-cover images with eight classes from six continents. We train four models on European regions, calibrate on held-out European images, and treat the other five continents as real shift, with the same corruptions applied to held-out European images as synthetic shift (details in \cref{app:landcover}). The failure carries over: at matched per-image error, the other continents cost 6.2 points more class-wise coverage than corruption, in every model and continent (\cref{tab:landcover-continents}). The repair also carries over: with 20 labelled images it is 2.3 points short at the oracle's set size, and cross-fitting again gives the hardest target, Africa, the smallest prior weight (\cref{tab:landcover}). With images as the unit the repair is 0.2 points short. Bareland has too few European calibration pixels for a reliable clean threshold. Without it, clean calibration is 12.3 points short under real shift and 5.4 under corruption, and the repair 1.9 (\cref{app:landcover}). The cause was not analysed in this domain, but the failure and the repair are not specific to driving.

Where other domains resemble the target, the labels add less. Weighted conformal prediction on the other continents needs no labels and comes closer to 90\% than the repair on Asia, North America, Oceania and South America, with larger sets on three of them, but falls behind it on Africa, the continent least like any other, as it does at night, although without bareland the Africa margin is small (3.2 against 3.0 points). Target labels therefore matter most where no other domain resembles the target. Separately, with eight classes and many pixels per class, the union over domains and the labelled audit come closer to 90\% with sets only about 1.3 times the oracle's, so their cost in set size is a feature of driving's many rare classes.

\begin{table}[t]
	\centering\small\setlength{\tabcolsep}{3pt}
	\caption{\textbf{On aerial land-cover images the repair reaches the oracle's set size, and labels matter most on the
	continent least like the others.} Four models trained on European OpenEarthMap regions and calibrated on held-out
	European images; real shift: the other five continents. Mean over models and continents, and Africa alone.
	Without shift, clean calibration is 4.8 points short, almost all from bareland, a class with about 300
	calibration pixels. Per-model results and the matched comparison are in \cref{tab:landcover-models}.}
	\label{tab:landcover}
	\begin{adjustbox}{max width=\linewidth}\begin{tabular}{lrrr}
\toprule
Method (20 labelled target images where used) & Shortfall & Set size & Shortfall, Africa \\
\midrule
Clean calibration & 15.9 & 1.49 & 23.8 \\
Target labels only & 3.9 & 2.37 & 4.1 \\
Other continents only (no labels) & 3.1 & 2.18 & 6.6 \\
Weighted conformal on other continents (no labels) & 2.1 & 2.32 & 5.3 \\
Union over domains & 0.8 & 2.95 & 1.9 \\
Labelled audit & 1.4 & 3.09 & 1.7 \\
\textbf{Repair} & 2.3 & 2.32 & 3.6 \\
Oracle & 0.0 & 2.35 & 0.0 \\
\bottomrule
\end{tabular}
\end{adjustbox}
\end{table}

\begin{table}[t]
	\centering\small\setlength{\tabcolsep}{4pt}
	\caption{\textbf{Every robustness check leaves the findings in place.} Each row tests an explanation that would weaken a finding. Matched gap: extra
	class-wise coverage loss under real shift at matched per-image error rate. Repair: shortfall at 20 labelled target
	images, pixel level unless stated.}
	\label{tab:robustness}
	\begin{tabular}{>{\raggedright\arraybackslash}p{3.3cm}>{\raggedright\arraybackslash}p{4.0cm}>{\raggedright\arraybackslash}p{6.6cm}}
\toprule
Check & Could explain away & Outcome \\
\midrule
Second source (3 Mapillary-trained models) & a quirk of Cityscapes training & coverage loss 11.0--12.7 points under real vs 1.5--3.7 under synthetic shift; matched gap $+5.5$ to $+6.1$; repair 2.2--2.4 (\cref{tab:second-source}) \\
Same labelling protocol (ACDC only) & label-mapping mismatch as ``new content'' & matched gap $+7.4$ on ACDC vs $+5.0$ on remapped test sets; repair 2.6 vs 2.5 (\cref{tab:protocol}) \\
Disjoint recordings & near-duplicate frames flattering the repair & labelled and test images from different recordings: repair 3.0 against 2.5 with random splits, image level 1.4 against 1.2 (\cref{app:recordings}) \\
Full resolution ($1024\times2048$, SegFormer-B5) & downsampling artefacts & matched gap larger (lower interval end 4.97 vs 3.51); repair 2.59 vs 2.49 \\
Coverage target 80\% and 95\% & a property of the 90\% level & matched gap positive in 13 of 14 models at both levels; repair 3.8 points short at 80\% and 1.6 at 95\% (sets 0.9 and 1.1 times the oracle's), closer than target labels alone in every model \\
All corruption severities pooled & too few matched night images at severity 3 & matched gap $+3.3$ to $+7.2$, positive in 12 of 14 models (every public model) \\
100 or 250 sampled pixels per image & pixel sampling density & image-level repair unchanged \\
\bottomrule
\end{tabular}

\end{table}
\section{Discussion and limitations}
\label{sec:discussion}

\paragraph{What synthetic benchmarks can tell.} Synthetic corruptions change how images look but keep what is in them. This is plausibly why they rank models by mean accuracy much as real adverse conditions do \citep{agnihotri2025synthetic} while overstating the robustness of class-wise uncertainty: real shift brings new content, such as other road layouts, vehicles and vegetation, which the model reads as the wrong class over whole regions. A class-wise guarantee should therefore be validated on real shifted data, or at least on data with new scene content.

\paragraph{Guarantees need an assumption at this budget.} The repair has no assumption-free guarantee, and by \cref{cor:impossible} and the lower bounds of \citet{han2026label} none is possible at useful set sizes with about 20 labelled images. What the repair offers is an explicit assumption whose cost \cref{thm:bound} states: the one-sided gap between the prior and the target. Night shows the limit, since every other domain looks easier and the repair stays furthest from its target there. Cheaper certificates and spending labels on the classes most likely to fail are natural next steps.

\paragraph{Limitations.} Our real shifts are fixed, known test sets, while deployment shift is continuous and mixed. The repair assumes the target can be identified and a few of its images labelled, and labelling 20 segmentation images is a real cost. The cause is tested only on driving scenes. On aerial land cover the failure and the repair carry over, but continents also differ in sensor and resolution, so that shift mixes content with appearance. There, label-free reweighting of the other continents matches or beats the repair except on the least similar continent. Medical and indoor segmentation remain untested. The three mixture-of-experts models were trained by us and are weaker than the public models, and the one exception to the matched gap is among them. Against Gaussian and shot noise, which destroy several models, the matched gap is mostly negative, and corruptions that overlay new elements, such as snow, were not tested. IDD-C applies the same corruptions to new scenes, but cannot separate every aspect of content from appearance. Coverage is measured on about 500 sampled pixels per image, which under-represents very small objects. Finally, we describe which confusions change but not why the models make them. Explaining this from inside the models is future work.
\section{Conclusion}
\label{sec:conclusion}

Synthetic corruptions make class-wise conformal guarantees for segmentation look far more robust than they are, whereas real distribution shift breaks them. Most of the extra error comes from changed confusions that follow new scene content, often whole regions given the wrong class. Calibrating on other real domains plus about 20 labelled target images brings class-wise coverage to within about 3 points of its target at the oracle's set size, and a one-sided bound says what remains and when it grows. Robustness of uncertainty should be tested where scene content changes, not only where pixels are corrupted.

\bibliographystyle{plainnat}
\bibliography{references}

\appendix
\section*{Appendix overview}
\label{app:overview}

\begin{itemize}
	\item \cref{app:setup} gathers the experimental details: models, the matched comparison, the error decomposition
	and the implementation of the repair.
	\item \cref{app:validity,app:failure,app:cause,app:repair,app:generality} give further results for
	\cref{sec:what-breaks,sec:why,sec:repair,sec:generality}, in the order of the paper.
	\item \cref{app:proofs} proves the results of \cref{sec:repair}.
	\item \cref{app:repro} describes the code and how to reproduce every number.
\end{itemize}

\section{Setup details}
\label{app:setup}

This section gives the details behind \cref{sec:setup} and the procedures used in later sections.

\subsection{Models}
\label{app:models}

\begin{table}[ht]
	\centering\small
	\caption{The 14 Cityscapes-trained models.}
	\label{tab:models}
	\begin{tabular}{lll}
\toprule
Model & Architecture & Source \\
\midrule
DeepLabV3+ R101 & CNN & MMSegmentation \\
OCRNet HRNet-W48 & CNN & MMSegmentation \\
SETR-PUP ViT-L & Transformer & MMSegmentation \\
SegFormer-B2 & Transformer & Hugging Face \\
SegFormer-B5 & Transformer & Hugging Face \\
Mask2Former R50 & Mask classification & Hugging Face \\
Mask2Former Swin-T & Mask classification & Hugging Face \\
Mask2Former Swin-L & Mask classification & Hugging Face \\
OneFormer Swin-L & Mask classification & Hugging Face \\
EoMT ViT-L & Mask classification & Hugging Face \\
Rein DINOv2-L & Mask classification & Rein (official) \\
BiSeNetV2-MoE & Sparse MoE & trained by us \\
DDRNet-MoE & Sparse MoE & trained by us \\
SegFormer-MoE & Sparse MoE & trained by us \\
\bottomrule
\end{tabular}
\end{table}

The 11 public models use their released Cityscapes checkpoints (\cref{tab:models}). The three mixture-of-experts
models were trained by us. Three further models, dense mixture-of-experts versions of the same three networks, are
used only as an independent check of the bound in \cref{app:bound-check}.

\subsection{Matched comparison}
\label{app:matched}

Images are binned by per-image error rate (width 0.05). In each bin the same number of distinct images is drawn from
the real test set and from the pooled synthetic set. On each of 200 draws the class-wise coverage loss of clean
thresholds is computed on both matched sets, and the interval is the 2.5th to 97.5th percentile of the per-draw
difference. A real test set enters a model's mean only if at least 20 of its images can be matched. At severity 3
all seven do in every model (ACDC night with 22 to 123 matched images). These intervals
reflect the randomness of matching only. A bootstrap that also resamples the calibration images, each real test set
and the synthetic images with replacement before matching (200 draws) gives intervals about twice as wide. Their lower
end stays above zero in the same 13 models, with the smallest at 2.4 points.

\subsection{Error decomposition}
\label{app:decomposition}

The decomposition of \cref{eq:decomposition} uses full-resolution confusion counts with add-one smoothing of the
source confusions and 1000 joint bootstraps over source and target images.

\subsection{Repair implementation}
\label{app:repair-impl}

\Cref{eq:repair} is computed per class from the prior scores, sorted once per target, and the sorted labelled scores.
The level $(1-\alpha)(V_k+1)/V_k$ is capped at 1, where the threshold is infinite (full set). For cross-fitting, the
labelled images are split at random (seeded per model, test set, budget and draw), and the shortfall on the held-out
half uses classes with at least 50 pixels there. Prior pixels are pooled over the prior domains, so each domain
counts in proportion to its size. \emph{Target labels only} uses the clean threshold for a class whose labelled
pixels give no finite threshold (fewer than 9 at $\alpha=0.1$); \emph{full set when too few} returns the full set
instead. At the image level, the prior is the same pooled set of images, $W=20$ is fixed, and target labels only
uses the clean threshold for a class in fewer than 9 labelled images. An image counts for a class if it holds at
least 5 sampled pixels of it, and a class is scored at the image level if at least 20 test images hold it. The per-class variant picks a weight for classes with at least 200
labelled pixels and the per-target weight otherwise. There are 50 label draws per model, test set and budget for the
pixel-level repair and 20 for the image level. Budgets above half of a test set's images are skipped.

\FloatBarrier
\section{Validity without shift}
\label{app:validity}

This section supports the statement of \cref{sec:what-breaks} that clean class-wise calibration keeps its promise
without shift. The 400 clean Cityscapes images, calibration images and no-shift control together, are split at random
by image into 250 calibration and 150 test images, the sizes used in the paper, 1000 times per model. Images are
exchangeable, so these splits show what a valid class-wise method does on test sets of this size.

\paragraph{The guarantee holds at the image level.}
With class-wise conformal risk control and images as units, every class averages at least 90\% coverage over the
splits in every model. At the pixel level, where no guarantee applies, the classes present in every split average
between 86.7 and 90.2\% (median 89.9\%). The lowest are classes such as fence, whose pixels sit in few images.

\begin{figure}[ht]
	\centering
	\includegraphics[width=\linewidth]{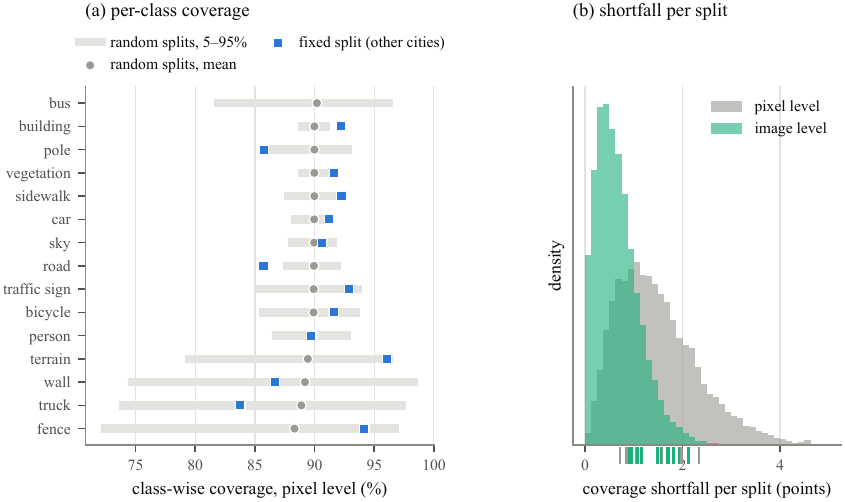}
	\caption{\textbf{Without shift, clean class-wise calibration stays at its target up to chance.} (a)~Pixel-level
	coverage per class over 1000 random image splits of the clean Cityscapes images (mean and 5--95\% range, mean
	over the 11 public models) and on the paper's fixed split, whose test images come from other cities; classes
	with at least 200 test pixels in most splits. (b)~Coverage shortfall per split for all 14 models; ticks mark each model's fixed split.}
	\label{fig:validity}
\end{figure}

\paragraph{Chance level of the shortfall.}
On a single split the coverage shortfall averages 1.5 points at the pixel level and 0.7 at the image level, and
about two classes fall more than 3 points below 90\% by chance. The fixed split of the paper, calibration images
against the control from other cities, lies inside this distribution in every model (\cref{fig:validity}). Road and
pole fall slightly below their random-split range in about half of the models, a small difference between cities.

\FloatBarrier
\section{The failure: further results}
\label{app:failure}

This section extends \cref{sec:what-breaks}: the matched gap at other targets and severities, what test-set averages
show, and how the images of \cref{fig:qualitative} were chosen.

\paragraph{Other targets, severities and noise.}
\phantomsection\label{app:failure-other}
At $\alpha=0.05$ the matched gap is $+2.2$ to $+7.5$ points and at $\alpha=0.2$ it is $+5.6$ to $+14.6$, both in 13 of 14 models, with thresholds and loss at the same level. Pooling all five severities matches far more images (51--100\% of ACDC night
in every model, against 15--82\% at severity 3). The gap shrinks to $+3.3$ to $+7.2$ and remains positive in 12
of 14 models, including every public model. It shrinks on the other test sets too, so the narrower range is not only
night. Leaving ACDC night out at severity 3, the gap stays positive in the same 13 models (mean $+5.2$ against
$+6.4$). We found no explanation for the sparse SegFormer mixture-of-experts model, the one exception at severity 3. Against Gaussian and shot noise the gap is mostly negative, because
these corruptions destroy several of the models, so the synthetic pool contains only the non-noise corruptions.

\paragraph{Test-set averages.}
\phantomsection\label{app:test-set-averages}
Averaged over whole test sets, a real shift loses about as much class-wise coverage as a synthetic corruption with the
same average error rate. A curve of coverage loss against error rate fitted over all synthetic conditions and
severities leaves visible positive residuals for real shift in only 6 of 14 models. The excess of \cref{sec:what-breaks}
is a property of images at equal error rate. The two views differ because equal average error does not mean equal
per-image error: a real test set mixes nearly correct images with very hard ones, and the shortfall, a mean over
classes of losses clipped at zero, does not grow linearly with the error rate. Matching compares the same
distribution of per-image error on both sides.

\paragraph{Qualitative figure.}
\phantomsection\label{app:qualitative}
For \cref{fig:qualitative}, the real image is the one at the median error rate of its test set among unlabelled
images in which the sidewalk covers at least 5\% of the labelled pixels. Its synthetic partner is the Cityscapes-C
image of closest error rate. Across all images of this model, real and synthetic images with the same error rate miss
the same median share of pixels (16\% at 5--10\% error, 23\% at 10--20\%). The shortfall sits in particular classes
(sidewalk, bus, fence, road), while sky and car do not lose coverage.

\FloatBarrier
\section{The cause: further results}
\label{app:cause}

This section adds evidence for \cref{sec:why}: where the class mix matters, how class-level the errors are, and why
clean error models do not transfer.

\paragraph{Where the class mix matters.}
The class mix changes \emph{where} errors fall, not how many there are. On IDD, an error model that knows the target's
class mix recovers far more of the per-class error profile (median recovered share $0.44\to0.91$, every public model),
while the number of errors is unchanged.

\paragraph{Class-level share of error.}
With $\eta^2$, the share of the variance of the per-pixel error indicator explained by the predicted class, errors
under real shift are more class-level than under synthetic shift at matched error rate and predicted-class mix: 0.139
against 0.099 in 10 of 11 public models, and 0.301 against 0.150 in the three mixture-of-experts models
(\cref{tab:eta2}). Crossing scenes (Cityscapes, IDD) with corruption (clean, Cityscapes-C), $\eta^2$ is 0.05, 0.07, 0.17
and 0.24 for the public models: new scenes raise it, corruption does not. Foggy Cityscapes stays at 0.05 to 0.07 at every fog
density, as low as clean Cityscapes.

\begin{table}[ht]
	\centering\small
	\caption{\textbf{Class-level share of error at matched error rate.} $\eta^2$ of the per-pixel error indicator on the
	predicted class, real minus matched synthetic shift, after reweighting both sides to their common predicted-class
	mix; mean over the 11 public models. Images matched: share of the real test set's images that can be matched. ACDC
	night is reversed. This is not an artefact of matching only its easier images: with all five severities pooled,
	83\% of night images are matched and the difference is $-0.066$ (other test sets change by at most 0.014; overall
	0.140 against 0.097, 10 of 11 models).}
	\label{tab:eta2}
	\begin{tabular}{lrr}
\toprule
Condition & $\eta^2$, real minus synthetic & Images matched \\
\midrule
IDD & $+0.151$ & 0.80 \\
BDD100K & $+0.057$ & 0.79 \\
ACDC fog & $+0.046$ & 1.00 \\
ACDC rain & $+0.039$ & 0.99 \\
Mapillary & $+0.022$ & 0.90 \\
ACDC snow & $+0.022$ & 0.97 \\
ACDC night & $-0.057$ & 0.39 \\
\bottomrule
\end{tabular}
\end{table}

\paragraph{Clean error models do not transfer.}
An error model $g$ assigns each pixel a predicted error probability from its predicted class (and, optionally, one
of ten softmax-confidence bins), fitted as the error rate of each cell on clean pixels. On a target it is first
shifted on the logit scale so that its mean equals the target's error rate. With $e$ the per-pixel error indicator
and $c$ the cell, the \emph{explainable} variance is $\eta^2$ of $e$ on $c$, the most any function of the cell can
explain, and the \emph{recovered share} is $\big(1-\mathbb{E}[(e-g)^2]/\mathrm{Var}(e)\big)/\eta^2$. It is 1 when the
model matches the target's error rate in every cell. The cross-fitted version estimates $\eta^2$ by five-fold
cross-fitting over images. For the class mix above, the clean per-class error profile is corrected to the target's
true class mix by Bayes' rule with the clean confusion matrix.
An error model fitted on clean data, the error rate per predicted class, recovers 0.41 of the explainable error
variance under real shift against 0.68 under synthetic shift (every public model; cross-fitted 0.53 against 0.83).
Adding the softmax confidence raises both but keeps the gap (0.69 against 0.80, 9 of 11). Within a predicted class,
confidence ranks errors about equally well under both shifts. What fails to transfer is the per-class error rate,
which is what class-wise thresholds encode.

\paragraph{Label mapping and shared errors.}
Removing Mapillary classes with an ambiguous mapping to Cityscapes leaves $\eta^2$ unchanged (0.119 against 0.115).
Different models make overlapping errors: a pair of models shares 36--46\% of its error mass, though only 2--29\% of
wrong regions are wrong in a majority of models. Pseudo-labels from other models are therefore a weak substitute for
target labels (\cref{app:other-methods}).

\paragraph{The wrong-region measure.}
The comparison of \cref{fig:regions} does not depend on how segments are defined. With minimum segment sizes of 25, 50, 100 and 400 labelled pixels, the matched
share is 0.46, 0.46, 0.44 and 0.40 under real shift against 0.34, 0.33, 0.33 and 0.29 under Cityscapes-C, higher in
every model at each size, and IDD and IDD-C stay within 0.01 of each other. Counting instead the wrong pixels in
ground-truth regions (connected regions of one true class with at least 100 labelled pixels) of which more than half
are wrong, a measure that does not depend on how predictions fragment, gives 0.44 against 0.39 for Cityscapes-C and
0.39 against 0.34 for Foggy Cityscapes, higher in 11 of 14 models. By model family, real shift exceeds Cityscapes-C
for the five pixel classifiers (0.40 against 0.28), the six mask-classification models (0.34 against 0.23) and the
three mixture-of-experts models (0.73 against 0.58). Without matching, on the same 150 IDD images, the corruptions
raise the error rate from 9.3 to 13.2\% and the share from 0.54 to 0.60. On the same Cityscapes images they raise
the error rate from 4.6 to 8.5\% and the share from 0.31 to 0.40. Corruption thus adds about as much on new scenes
as on familiar ones, and at a similar average error the uncorrupted new scenes of IDD (0.54 at 9.3\%) exceed the
corrupted familiar scenes (0.40 at 8.5\%).

\FloatBarrier
\section{The repair: further results}
\label{app:repair}

This section completes \cref{sec:repair}: all methods, how the prior weight is chosen, which prior to use, the image
level, other approaches, single-class sets and how tight the bound is on data.

\subsection{All methods and per-model results}
\label{app:repair-all}

\Cref{tab:repair-full} adds further baselines, prior ablations at fixed weight 25, the per-class weight and the CovGap
to \cref{tab:repair}. \Cref{tab:per-model} gives the repair for each model.

\begin{table}[ht]
	\centering\small
	\caption{\textbf{All methods.} As \cref{tab:repair}, with further baselines, prior ablations at fixed weight 25 and
	the per-class weight. CovGap: mean over classes of $|\text{coverage}-90|$ \citep{ding2023class}.}
	\label{tab:repair-full}
	\begin{adjustbox}{max width=\linewidth}\begin{tabular}{llrrrr}
\toprule
 & Method & Shortfall & Classes $>$10 below & Set size & CovGap \\
\midrule
\multicolumn{6}{l}{\emph{Simplest baselines}} \\
 & Clean calibration (no adaptation) & 21.1 & 8.1 & 1.25 & 21.8 \\
 & Target labels only & 5.2 & 2.2 & 2.88 & 7.1 \\
 & Other real domains only (no labels) & 5.7 & 2.4 & 2.75 & 8.4 \\
 & All real data pooled with equal weight & 5.6 & 2.3 & 2.75 & 8.3 \\
 & Temperature scaling, then clean calibration & 22.3 & 8.3 & 1.19 & 23.0 \\
 & One threshold for all classes, on target labels & 16.0 & 6.5 & 2.30 & 17.9 \\
\multicolumn{6}{l}{\emph{No target labels}} \\
 & APS score, clean calibration & 4.4 & 1.8 & 6.04 & 8.9 \\
 & Randomised APS, clean calibration & 12.6 & 5.4 & 1.71 & -- \\
 & RAPS, clean calibration & 13.5 & 5.6 & 1.64 & -- \\
 & Weighted conformal, clean calibration & 10.7 & 4.8 & 3.61 & 13.0 \\
 & Weighted conformal, other real domains, image context & 4.8 & 2.2 & 4.03 & 7.6 \\
\multicolumn{6}{l}{\emph{Existing methods}} \\
 & Clustered conformal \citep{ding2023class} & 6.2 & 2.8 & 3.30 & 8.9 \\
 & Multi-environment resizing \citep{duchi2025predictive} & 5.2 & 2.0 & 4.39 & 8.7 \\
 & Union over domains \citep{yang2026multi} & 2.0 & 0.7 & 6.03 & 8.5 \\
 & Weighted conformal on other real domains \citep{tibshirani2019conformal} & 3.7 & 1.8 & 3.44 & 6.8 \\
 & Synthetic-powered inference \citep{bashari2026synthetic} & 3.5 & -- & 5.97 & -- \\
 & Labelled audit \citep{han2026label} & 0.8 & 0.3 & 11.24 & 6.2 \\
\multicolumn{6}{l}{\emph{20 labelled target images}} \\
 & Per-class temperature scaling & 21.3 & 8.2 & 1.22 & 22.0 \\
 & Target labels only, full set when too few \citep{han2026label} & 4.0 & 1.7 & 7.45 & 6.3 \\
\multicolumn{6}{l}{\emph{Prior ablations (weight 25)}} \\
 & Clean Cityscapes prior + labels & 5.0 & 2.2 & 2.71 & 6.6 \\
 & Clean + synthetic corruptions prior + labels & 4.4 & 1.9 & 2.93 & 6.1 \\
 & Real prior, target's whole dataset left out & 3.0 & 1.2 & 3.31 & 5.2 \\
 & Real prior + labels & 2.9 & 1.2 & 3.24 & 5.1 \\
\multicolumn{6}{l}{\emph{Weight choice}} \\
 & Repair, one weight per class & 2.4 & 1.0 & 3.19 & 4.9 \\
\multicolumn{6}{l}{\emph{Ours}} \\
 & \textbf{Repair}: other real domains + target labels & 2.6 & 1.0 & 3.17 & 4.9 \\
\multicolumn{6}{l}{\emph{Reference}} \\
 & Oracle (calibrated on the test pixels) & 0.0 & 0.0 & 3.26 & 0.3 \\
\bottomrule
\end{tabular}\end{adjustbox}
\end{table}

\begin{table}[ht]
	\centering\small
	\caption{\textbf{Per-model repair results.} Shortfall at 20 labelled target images under real shift (mean over seven
	test sets) and on the no-shift control; set sizes of the repair and the oracle.}
	\label{tab:per-model}
	\begin{tabular}{lrrrrrr}
\toprule
 & \multicolumn{4}{c}{Shortfall, real shift} & \multicolumn{2}{c}{Set size} \\
\cmidrule(lr){2-5}\cmidrule(lr){6-7}
Model & Clean & Target only & Repair & Repair, no shift & Repair & Oracle \\
\midrule
DeepLabV3+ R101 & 25.7 & 5.8 & 2.7 & 0.1 & 2.62 & 2.86 \\
OCRNet HRNet-W48 & 21.2 & 4.4 & 2.3 & 0.1 & 2.23 & 2.36 \\
SETR-PUP ViT-L & 11.9 & 4.2 & 2.2 & 0.4 & 1.52 & 1.53 \\
SegFormer-B2 & 16.9 & 4.8 & 2.6 & 0.1 & 2.29 & 2.30 \\
SegFormer-B5 & 16.8 & 4.8 & 2.5 & 0.2 & 2.05 & 2.29 \\
Mask2Former R50 & 20.7 & 5.7 & 2.9 & 0.5 & 2.15 & 2.51 \\
Mask2Former Swin-T & 21.5 & 5.5 & 2.5 & 0.2 & 1.81 & 2.07 \\
Mask2Former Swin-L & 15.5 & 5.1 & 2.5 & 0.4 & 1.44 & 1.66 \\
OneFormer Swin-L & 14.8 & 4.9 & 2.4 & 0.4 & 1.30 & 1.49 \\
EoMT ViT-L & 10.1 & 4.1 & 2.2 & 0.4 & 1.90 & 2.13 \\
Rein DINOv2-L & 8.3 & 4.1 & 2.2 & 0.4 & 1.09 & 1.24 \\
BiSeNetV2-MoE & 46.5 & 6.8 & 2.6 & 0.0 & 10.34 & 9.83 \\
DDRNet-MoE & 37.6 & 7.0 & 2.8 & 0.1 & 7.37 & 7.38 \\
SegFormer-MoE & 27.6 & 6.1 & 3.4 & 0.5 & 6.27 & 5.99 \\
\bottomrule
\end{tabular}
\end{table}

\subsection{Choosing the prior weight}
\label{app:weight}

\paragraph{Cross-fitting.}
The labelled images are split in halves at random. \cref{eq:repair} is fitted on the prior plus one half, the
shortfall is measured on the other half, the halves are swapped, and the weight with the smallest mean shortfall is
chosen. Weights within 0.25 points of the best count as equal and the larger one is taken, since it gives smaller
sets. The chosen weight is smaller for night than for the other test sets in 13 of 14 models (median 50 against 400).

\paragraph{Fixed weights.}
Among fixed weights at 20 labelled images, the repair is 3.27, 2.95, 2.72, 2.60, 2.65 and 2.88 points short for
weights 10, 25, 50, 100, 200 and 400, and 3.22, 3.61, 4.04 and 4.51 for 800, 1600, 3200 and 6400: larger weights
trust the other domains too much. The best fixed weight is 100 or 200 in 12 of 14 models, yet cross-fitting mostly
selects 400, because with ten images per half many weights look equally good and ties go to the larger weight. The
cost is small: a fixed 100 does about as well as the cross-fitted choice (2.60 against 2.56), but it is known only
after the fact and does not adapt to night. For the same reason, widening the cross-fitting grid to 6400 makes the
per-target choice slightly worse (2.69).

\paragraph{One weight per class.}
One weight per class, chosen the same way for classes with at least 200 labelled pixels and set to the per-target
weight otherwise, is better in every model by 0.05 to 0.17 points (2.43 against 2.56; with disjoint recordings 2.84
against 2.98), and unaffected by the wider grid (2.41). We keep one weight per target because the gain is small, rare
classes fall back to it anyway, and a single weight is easier to inspect.

\subsection{Which prior: equal set size}
\label{app:prior}

A real prior gives larger sets than a clean or a synthetic one, and larger sets cover more. To separate the two, the
clean and synthetic priors are given a stricter level until their mean set size equals the real prior's at the same
weight, with the shortfall still measured against 90\%. The real prior stays closer to 90\% at every weight
(\cref{tab:prior-equal-size}). At weight 25, used for the ablations of \cref{tab:repair-full}, most of the gap there
comes from set size. At the weights cross-fitting selects, the other priors leave about 1.3 times the real prior's
shortfall at equal set size, and the real prior is lower in about three quarters of the model and test-set pairs.

\begin{table}[ht]
	\centering\small
	\caption{\textbf{A real prior stays ahead when the other priors are made equally conservative.} Mean shortfall at
	20 labelled images over the 14 models and seven real test sets, 50 draws of the labelled images, drawn separately from those of \cref{tab:repair-full}, hence
	differences of up to 0.05 points. Same level: the
	prior at a miss level of 10\%, with its set size in brackets. Equal set size: the prior at the stricter level
	that gives the real prior's set size (interpolated). The cross-fitted weight is mostly 400.}
	\label{tab:prior-equal-size}
	\begin{tabular}{rrrrrrr}
\toprule
 & \multicolumn{2}{c}{Real prior} & \multicolumn{2}{c}{Clean prior} & \multicolumn{2}{c}{Clean + synthetic prior} \\
\cmidrule(lr){2-3}\cmidrule(lr){4-5}\cmidrule(lr){6-7}
Weight & Shortfall & Set size & Same level & Equal set size & Same level & Equal set size \\
\midrule
25 & 2.9 & 3.24 & 4.9 (2.71) & 3.3 & 4.4 (2.93) & 3.3 \\
100 & 2.6 & 3.04 & 6.5 (2.31) & 3.5 & 5.2 (2.58) & 3.3 \\
400 & 2.9 & 2.92 & 9.5 (1.94) & 3.9 & 6.9 (2.29) & 3.7 \\
\bottomrule
\end{tabular}

\end{table}

\subsection{Image level and spread over label draws}
\label{app:image-level}

\Cref{tab:image-level} repeats the label-budget comparison of \cref{fig:budget} with images as the unit.

\begin{table}[ht]
	\centering\small
	\caption{\textbf{Image level.} Shortfall / mean set size against the number of labelled target images, real shift,
	mean over 14 models. Target labels only has no finite threshold for a class in fewer than 9 labelled images
	(\cref{cor:impossible}) and then uses the clean threshold; with 5 labelled images this holds for every class.}
	\label{tab:image-level}
	\begin{tabular}{lrrrr}
\toprule
Labelled images & 5 & 10 & 20 & 50 \\
\midrule
Clean calibration & 18.4 / 2.68 & 18.4 / 2.68 & 18.4 / 2.68 & 18.7 / 2.68 \\
Target labels only & 18.4 / 2.68 & 10.1 / 3.71 & 6.2 / 3.87 & 2.2 / 4.03 \\
Repair & 1.8 / 3.76 & 1.5 / 3.71 & 1.2 / 3.63 & 0.9 / 3.50 \\
Oracle & 0.0 / 3.96 & 0.0 / 3.95 & 0.0 / 3.96 & 0.0 / 3.97 \\
\bottomrule
\end{tabular}
\end{table}

\paragraph{Spread over label draws.}
\phantomsection\label{app:spread}
Under real shift, for one model and test set at 20 labelled images, the repair's shortfall has a standard deviation
of 1.0 points across label draws, against 2.2 for target labels alone. One draw in ten leaves the repair more than
3.8 points short at the pixel level and 1.9 at the image level. For target labels alone the figure is 8.0 at both
levels.

\subsection{Other approaches}
\label{app:other-methods}

\paragraph{The labelled audit.}
\phantomsection\label{app:audit}
The audit of \citet{han2026label} holds all class-wise thresholds simultaneously with probability $1-\delta$
($\delta=0.05$). With pixels as units it is 0.85 points short, at sets 3.5 times the oracle's at 20 images (11.2
classes) and 2.7 times at 100. With images as units, as its guarantee requires, its thresholds are finite only for
classes present in at least 63 labelled images ($0.9^{63}\le\delta/(2K)$ with $K=19$), so at every budget used here it
returns the full set for every class.

\paragraph{Without target labels.}
The best label-free option is weighted conformal prediction \citep{tibshirani2019conformal} on the other real
domains. A logistic domain classifier separates calibration pixels from the target's unlabelled pixels. Its odds,
clipped at the 99.9th percentile of the calibration weights, estimate the likelihood ratio, and each class threshold
is the weighted quantile of that class's calibration scores with the test pixel's own weight at infinity, so that it
keeps its guarantee under covariate shift when the ratio is exact. With the pixel's log-probabilities as covariates it
improves on the unweighted other domains in every model (3.7 against 5.7 points short) but stays behind the repair in
every model, with larger sets (3.44 against 3.17). From clean data alone it falls 10.7 points short. Adding the
image's mean probabilities as context makes the weights degenerate (effective sample about 2\% of the calibration
pixels) and the result worse (4.8 points short at 4.03 classes). Without shift, the weighted rule on the other domains is 1.5 points short,
against 0.1 unweighted, because estimated weights add noise even where no reweighting is needed. Because these rules use no labels,
they are scored on all of the target's images.

\paragraph{Baseline settings.}
Unless noted, a baseline uses the 20 labelled target images and the prior of the repair (clean calibration images
and the other real test sets). \emph{Temperature scaling} fits one temperature on the labelled target pixels and
then calibrates class-wise on clean data. \emph{Clustered conformal} \citep{ding2023class} groups the 19 classes
into five clusters by k-means on quantiles of their clean scores and calibrates one threshold per cluster on the
labelled target pixels. \emph{Union over domains} \citep{yang2026multi} takes, per class, the largest threshold
over the prior domains, without target labels. \emph{Multi-environment resizing} \citep{duchi2025predictive}
scales a high quantile of each class's labelled target scores by the 80\% conformal quantile, over the prior domains,
of the ratio between a domain's threshold and the same quantile on a subsample of equal size. Classes with fewer than
20 labelled pixels keep the clean threshold. \emph{Synthetic-powered inference} \citep{bashari2026synthetic} uses
the prior, 2000 scores per class, as its synthetic pool ($\beta=0.4$). We report only its shortfall and set size, hence the empty entries in \cref{tab:repair,tab:repair-full}.

\paragraph{Pseudo-labels.}
Pseudo-labels from the other 13 models, used in place of target labels, help in only 8 of 14 models, mostly the
weaker ones, because the models share much of their error (\cref{app:cause}).

\paragraph{Gap-adjusted variant.}
\phantomsection\label{app:certified}
The labelled images are split into halves $A$ and $B$. On $A$, for class $k$ and domain $d$, the gap
$g_{dk}=\hat R_A(\theta_k^{\mathrm{ref}})-R_d(\theta_k^{\mathrm{ref}})$ is measured at the threshold
$\theta_k^{\mathrm{ref}}$ of the repair with $W=20$ fitted on $A$. It is shrunk towards the mean over classes,
$u_{dk}=(n_kg_{dk}+\kappa\bar g_d)/(n_k+\kappa)$ with $\kappa=5$ and $n_k$ the images in $A$ that contain the class,
and raised by $1.28\,\mathrm{sd}_{dk}/\sqrt{n_k+\kappa}$. Among domain weightings (target only, or total weight
5 to 80 spread by image count, uniformly, inversely to $u$, or over domains with $u\le0$), each with the level
$a=\alpha-\sum_dw_du_{dk}^+/(W+n+1)$ that keeps the bound of \cref{thm:bound} at $\alpha$, the one with the
smallest threshold on $A$ is calibrated on $B$ at level $a$. The halves are swapped and the larger threshold kept.
The margin is a normal approximation, and with fewer than 9 images per half Corollary~\ref{cor:impossible} still
applies, so this is a safeguard, not a certificate. On the label draws of \cref{tab:image-level},
it meets its target at the image level in every model (0.71 points short against 1.2 for the repair) and holds
without shift, but its sets are about 1.8 times larger (6.62 against 3.63; oracle 3.96). At night it is 0.13 points
short against 3.0, but only by returning almost every class (15.8 of 19 on average).

\subsection{Sets with a single class}
\label{app:single}

A set with one class is the answer a downstream system is most likely to act on, so we score these pixels apart
\citep{angelopoulos2023conformal}. Without shift, clean calibration returns a single class for 87\% of pixels and that
class is right 96.5\% of the time. Under real shift, at 20 labelled images, the share falls to 69\% and the single
class is right 83.6\% of the time (61.9\% at night), below 90\% in 46 of 98 model and test-set pairs. Most of the
shortfall lies elsewhere: on the pixels without a single-class set, clean thresholds cover only 25\%. Exact class-wise
coverage does not promise 90\% on single-class sets either. The oracle reaches 88.4\%, and the repair 88.9\%.

\subsection{How tight the bound is on data}
\label{app:bound-check}

On the 14 models at 20 labelled images, the image-level bound of \cref{thm:bound} held in 1189 of 1190 class-test set
pairs (the pairs in which at least 20 test images contain the class) (all within 1 point), had rank correlation 0.91 with the observed miss rate, and averaged 11.9\% against an
observed 7.6\%, about 4 points conservative. It is largest at night (14.5\% against 11.3\%). On the three dense
mixture-of-experts models of \cref{app:models}, it held in all 255 pairs (rank correlation 0.94). The pixel-level
version of the bound, which would need exchangeable pixels, was too optimistic on these models (rank correlation 0.58
against 0.94 at the image level).

\FloatBarrier
\section{Generality: further results}
\label{app:generality}

This section gives the tables and setup behind \cref{sec:generality}.

\subsection{Second source and labelling protocol}
\label{app:second-source}

\begin{table}[ht]
	\centering\small
	\caption{\textbf{Second source.} Three public models trained on Mapillary Vistas, calibrated on clean Mapillary.
	Left: class-wise coverage loss (points) on images matched by per-image error rate, and the share of the error
	increase carried by confusion change (\cref{eq:decomposition}, mean over targets). Right: shortfall at 20
	labelled target images (cross-fitted prior weight, as in \cref{tab:repair}) and the repair's set size with the
	oracle's in brackets.}
	\label{tab:second-source}
	\begin{adjustbox}{max width=\linewidth}\begin{tabular}{lrrrrrrr}
\toprule
 & \multicolumn{2}{c}{Matched coverage loss} & & \multicolumn{3}{c}{Shortfall, 20 labelled images} & \\
\cmidrule(lr){2-3}\cmidrule(lr){5-7}
Model (Mapillary-trained) & Real & Synthetic & Confusion share & Clean & Target only & Repair & Size (oracle) \\
\midrule
DeepLabV3+ R50 & 12.2 & 6.4 & 0.93 & 12.8 & 4.0 & 2.4 & 2.04 (2.24) \\
Mask2Former Swin-L & 9.4 & 3.3 & 0.92 & 10.9 & 5.0 & 2.4 & 1.11 (1.33) \\
MaskFormer R50 & 12.1 & 6.6 & 0.80 & 12.5 & 4.1 & 2.2 & 1.45 (1.76) \\
\bottomrule
\end{tabular}\end{adjustbox}
\end{table}

The three models are public checkpoints (Mask2Former Swin-L and MaskFormer R50 from Hugging Face, DeepLabV3+ R50
from MMSegmentation) that predict the 65 Mapillary classes. Their probabilities are summed within each of the 19
Cityscapes classes (with the mapping used for Mapillary targets) and renormalised, and the scores are
$s_k=1-P_{19}(k)$. Clean Mapillary validation images 0--249 calibrate, images 250--399 form the no-shift control
and, corrupted, the synthetic shift, and all 500 Cityscapes validation images join ACDC, BDD100K and IDD as real
shift. Each model runs at its official test size.

\begin{table}[ht]
	\centering\small\setlength{\tabcolsep}{4pt}
	\caption{\textbf{Same labelling protocol against remapped labels.} Mean over 14 models. Clean shortfall: clean
	calibration. Matched gap: real minus synthetic class-wise coverage loss at matched per-image error rate. Confusion
	share: part of the error increase carried by confusion change (above 1 when the class mix alone would have lowered
	the error). Repair at 20 labelled images.}
	\label{tab:protocol}
	\begin{adjustbox}{max width=\linewidth}\begin{tabular}{lrrrrr}
\toprule
Targets & Clean shortfall & Matched gap & Confusion share & Repair shortfall & Size (oracle) \\
\midrule
ACDC (same protocol) & 24.1 & $+7.4$ & 0.96 & 2.6 & 3.57 (3.63) \\
BDD, Mapillary, IDD (remapped) & 17.0 & $+5.0$ & 1.04 & 2.5 & 2.63 (2.76) \\
\bottomrule
\end{tabular}\end{adjustbox}
\end{table}

\subsection{Disjoint recordings}
\label{app:recordings}

For the check in \cref{tab:robustness}, each image is assigned to a recording: its recording folder in ACDC and its
scene folder in IDD. BDD100K and Mapillary hold single frames from many drives, so each image is its own recording. On
each draw, recordings are taken in random order until they hold at least the label budget, the labelled images are
drawn from them, and only images of the other recordings are tested. With 20 labelled images the repair is 3.0 points
short against 2.5 with random splits, target labels alone 5.9 against 5.2, and the image-level repair 1.4 against
1.2; the per-class weight gives 2.8.

\subsection{Land cover}
\label{app:landcover}

OpenEarthMap \citep{xia2023openearthmap} has 97 regions. We assign each to its continent as listed by the dataset
authors (Europe 26 regions and 855 images, Africa 596, Asia 621, North America 708, South America 524, Oceania 196).
European images are split by region into 60\% training, 20\% calibration and 20\% held out. The four models are
DeepLabV3 with a ResNet-50 backbone, SegFormer-B2, UperNet with ConvNeXt-T (initialised from ADE20K) and DINOv2-B with
a convolutional head on its last four layers. Each is trained for 20{,}000 iterations on $512\times512$ crops with
flips and rotations (AdamW, polynomial decay, batch 8) and reaches 0.66--0.69 mIoU on the European calibration
images. Bareland has only about 300 sampled pixels in the European calibration set, so its clean threshold is
unreliable. It is kept in every land-cover number. At pixel level it alone makes the no-shift control 4.8 points
short (1.2 without bareland; image level 0.1--0.4). Without bareland, under real shift, clean calibration is
12.3 points short against 5.4 under corruption (15.9 and 7.3 with it), target labels alone 2.6, the other continents
alone 2.6, weighted conformal prediction 1.7 and the repair 1.9; on Africa, clean calibration is 20.0, target labels
alone 3.0, weighted conformal 3.2 and the repair 3.0. With images as the unit (\cref{eq:crc}, $W=20$), the repair is
0.2 points short at sets of 3.18 classes against the oracle's 2.88, target labels alone 2.0 at 3.55, and clean
calibration 5.2. Pixel-level set sizes of weighted conformal prediction against the repair (oracle in brackets) are
2.21 against 2.34 (2.38) on Asia, 2.40 against 2.21 (2.11) on North America, 2.11 against 1.82 (1.86) on Oceania,
2.53 against 2.42 (2.37) on South America and 2.34 against 2.81 (3.01) on Africa. The analysis is the same as for driving scenes.

\begin{table}[ht]
	\centering\small\setlength{\tabcolsep}{3pt}
	\caption{\textbf{Land cover, per model.} Matched coverage loss: mean class-wise coverage loss on images matched by
	per-image error rate, other continents against the same corruptions on held-out European images. Shortfall at 20
	labelled target images, mean over the five continents; Weighted: weighted conformal prediction on the other
	continents, without labels.}
	\label{tab:landcover-models}
	\begin{adjustbox}{max width=\linewidth}\begin{tabular}{lrrrrrrrr}
\toprule
 & \multicolumn{2}{c}{Matched coverage loss} & \multicolumn{5}{c}{Shortfall, 20 labelled images} & \multicolumn{1}{c}{Set size} \\
\cmidrule(lr){2-3}\cmidrule(lr){4-8}\cmidrule(lr){9-9}
Model (trained on Europe) & Real & Synthetic & Clean & Target only & Other continents & Weighted & Repair & Repair (oracle) \\
\midrule
DeepLabV3 R50 & 17.7 & 10.4 & 18.7 & 4.0 & 3.6 & 2.5 & 2.6 & 2.63 (2.68) \\
SegFormer-B2 & 15.6 & 7.7 & 16.2 & 4.0 & 2.9 & 2.1 & 2.2 & 2.27 (2.30) \\
UperNet ConvNeXt-T & 16.0 & 10.3 & 16.8 & 3.9 & 2.7 & 2.0 & 2.2 & 2.43 (2.45) \\
DINOv2-B & 10.3 & 6.5 & 11.9 & 3.8 & 3.1 & 1.9 & 2.4 & 1.94 (1.95) \\
\midrule
Mean & 14.9 & 8.7 & 15.9 & 3.9 & 3.1 & 2.1 & 2.3 & 2.32 (2.35) \\
\bottomrule
\end{tabular}
\end{adjustbox}
\end{table}

\begin{table}[ht]
	\centering\small\setlength{\tabcolsep}{3pt}
	\caption{\textbf{Land cover, per continent.} Mean over the four models. Smallest gap: the smallest matched gap
	(real minus synthetic) over models. Weighted: weighted conformal prediction on the other continents, without
	labels. Weight: median cross-fitted prior weight. Labels help most on Africa; on Asia, North America and Oceania the
	other continents alone are already as close as the repair.}
	\label{tab:landcover-continents}
	\begin{adjustbox}{max width=\linewidth}\begin{tabular}{lrrrrrrrrr}
\toprule
 & \multicolumn{3}{c}{Matched coverage loss} & \multicolumn{5}{c}{Shortfall, 20 labelled images} & \\
\cmidrule(lr){2-4}\cmidrule(lr){5-9}
Continent & Real & Synthetic & Smallest gap & Clean & Target only & Other continents & Weighted & Repair & Weight \\
\midrule
Africa & 21.8 & 10.9 & 7.2 & 23.8 & 4.1 & 6.6 & 5.3 & 3.6 & 100 \\
Asia & 14.9 & 8.9 & 3.5 & 15.3 & 3.4 & 2.1 & 1.7 & 2.1 & 400 \\
North America & 11.5 & 7.8 & 1.9 & 12.1 & 4.1 & 1.8 & 1.6 & 2.0 & 400 \\
Oceania & 10.9 & 5.5 & 3.1 & 11.3 & 5.3 & 1.6 & 0.7 & 1.7 & 400 \\
South America & 15.4 & 10.5 & 3.8 & 16.9 & 2.7 & 3.3 & 1.2 & 2.3 & 400 \\
\bottomrule
\end{tabular}
\end{adjustbox}
\end{table}

\FloatBarrier
\section{Proofs}
\label{app:proofs}

This section proves \cref{thm:bound}, \cref{prop:worst} and \cref{cor:impossible}.

\paragraph{Setting.}
Fix a class $k$. Images are the unit, and only images that contain class $k$ enter, the test image included. For image $i$ and threshold $\theta$, $\ell_i(\theta)\in[0,1]$ is the share of the
image's class-$k$ pixels with score above $\theta$. It is non-increasing and right-continuous in $\theta$. The
labelled target images $\ell_1,\dots,\ell_r$ and the test image $\ell_{r+1}$ are exchangeable, and this is the only assumption
about the target. The prior is a fixed risk curve $R_G(\theta)=\sum_d (w_d/W)R_d(\theta)$, a weighted average of the
mean image loss of other domains, with total weight $W$. Nothing is assumed about how the domains relate to the target.

\begin{proof}[Proof of \cref{thm:bound}]
Let $\tilde\theta=\inf\{\theta: W R_G(\theta)+\sum_{i\le r+1}\ell_i(\theta)\le\alpha(W+r+1)\}$.
(i) Since $\ell_{r+1}\le1$, the constraint defining $\hat\theta$ is at least as strict, so $\tilde\theta\le\hat\theta$ and
$\ell_{r+1}(\hat\theta)\le \ell_{r+1}(\tilde\theta)$ by monotonicity.
(ii) By right-continuity, $W R_G(\tilde\theta)+(r+1)\hat R_{r+1}(\tilde\theta)\le\alpha(W+r+1)$.
(iii) Adding and subtracting $W\hat R_{r+1}(\tilde\theta)$ and dividing by $W+r+1$ gives
$\hat R_{r+1}(\tilde\theta)\le\alpha+\lambda\big(\hat R_{r+1}(\tilde\theta)-R_G(\tilde\theta)\big)
\le\alpha+\lambda\big(\hat R_{r+1}(\tilde\theta)-R_G(\tilde\theta)\big)^+$.
(iv) $\tilde\theta$ is a symmetric function of the $r+1$ target images, so by exchangeability
$\mathbb{E}[\ell_{r+1}(\tilde\theta)]=\mathbb{E}[\hat R_{r+1}(\tilde\theta)]$. Combining (i), (iii) and (iv) proves the
claim.
\end{proof}

\noindent With several domains the excess splits as $\sum_d \frac{w_d}{W+r+1}\mathbb{E}[(\hat R_{r+1}-R_d)^+]$ at
$\tilde\theta$. With $W=0$ the bound is the conformal risk control guarantee \citep{angelopoulos2024conformal}. If the
prior is no easier than the target at the threshold, the guarantee is exact. The same argument with pixels as units
needs exchangeable pixels, which they are not (\cref{app:bound-check}).

\begin{proof}[Proof of \cref{prop:worst}]
Upper bound: by steps (i), (iv) and (ii) of the proof above, with $R_G\ge0$,
$\mathbb{E}[\ell_{r+1}(\hat\theta)]\le\mathbb{E}[\ell_{r+1}(\tilde\theta)]=\mathbb{E}[\hat R_{r+1}(\tilde\theta)]
\le\alpha(W+r+1)/(r+1)$. As in \cref{thm:bound}, $r$ is the number of labelled images that contain the class and is
held fixed.
Construction: fix $\theta_0<\theta_1$ and let every target image have the same loss curve, $\ell(\theta)=1$ for
$\theta<\theta_0$, $\ell(\theta)=a$ on $[\theta_0,\theta_1)$ and $0$ above, with $a=(\alpha(W+r+1)-1)/r\in[0,1]$. Let
$R_G(\theta)=1$ for $\theta<\theta_0$ and $0$ above. Below $\theta_0$ the constraint of \cref{eq:crc} fails, and at
$\theta_0$ it reads $ra+1\le\alpha(W+r+1)$, which holds with equality, so $\hat\theta=\theta_0$ and the test loss is
$a$. Its distance to the cap is $\alpha(W+r+1)/(r+1)-a=(r+1-\alpha(W+r+1))/(r(r+1))\le 1/(r+1)$, since
$\alpha(W+r+1)\ge1$. Here also
$\tilde\theta=\theta_0$ and the gap is $a$, so the bound of \cref{thm:bound} is $\alpha+\lambda a$, and
$\alpha+\lambda a-a=\alpha-(1-\lambda)a=\big(r+1-\alpha(W+r+1)\big)/\big(r(W+r+1)\big)=(1-\lambda-\alpha)/r$, which is
at most $1/(W+r+1)$ because $\alpha(W+r+1)\ge1$. Below $\theta_0$ the left side of \cref{eq:crc} equals 1, which
exceeds $\alpha$ since $\alpha<1$.
\end{proof}

\noindent Both distances are of the order of the finite-sample slack of conformal risk control itself, which is
attained only up to $2/(n+1)$ with $n$ calibration units when the loss curves have no jumps
\citep{angelopoulos2024conformal}. The construction uses step losses, so the comparison is one of order only.

\begin{proposition}[Valid rules]
\label{prop:loo}
A rule $T$ that maps $n$ labelled loss curves to a threshold satisfies
\[\mathbb{E}\big[\ell_{n+1}(T(\ell_1,\dots,\ell_n))\big]\le\alpha\]
for every exchangeable target if and only if, for every multiset $S$ of $n+1$ loss curves,
\[\textstyle\sum_{j=1}^{n+1}\ell_j\big(T(S\setminus\{\ell_j\})\big)\le\alpha(n+1),\quad S=\{\ell_1,\dots,\ell_{n+1}\}.\]
\end{proposition}
\begin{proof}[Proof sketch]
Sufficiency: conditional on the multiset of the $n+1$ curves, exchangeability makes the test curve a uniformly random
member. Necessity: take the target uniform over the orderings of $S$.
\end{proof}

\begin{proof}[Proof of \cref{cor:impossible}]
Only images that contain class $k$ carry a loss for class $k$, so apply \cref{prop:loo} to those: $r$ labelled ones
and the test image. Suppose $T$ returns a finite threshold $\theta$ on some $r$ curves $\ell_1,\dots,\ell_r$. Add a curve
$\ell^\ast$ with $\ell^\ast(\theta)=1$ (all its class-$k$ pixels score above $\theta$) to form $S$. The term of $\ell^\ast$ in
$\sum_{j}\ell_j(T(S\setminus\{\ell_j\}))$ alone equals 1, which exceeds $\alpha(r+1)$ whenever $r+1<1/\alpha$, that is,
$r<\lceil1/\alpha\rceil-1$. So a valid $T$ cannot return a finite threshold on any $r$ curves with $r$ below that
number. Prior information enters only through which valid $T$ is chosen, and it cannot relax the condition.
\end{proof}

\noindent \citet{han2026label} prove matching label-complexity lower bounds for classification. With their
simultaneous guarantee over all $K=19$ classes at $\delta=0.05$ the boundary moves from 9 to 63 labelled units per
class, since $0.9^{63}\le\delta/(2K)$.

\FloatBarrier
\section{Reproducibility}
\label{app:repro}

\paragraph{Code.}
The code is archived as release v1.0.0 at \url{https://doi.org/10.5281/zenodo.24784423} and the record links to the GitHub repository, whose v1.0.0 release also holds the checkpoints of our models. Every
number in the paper is produced by it, with one entry script per section. The repository's README maps each section,
figure and table to its script.

\paragraph{Models, data and compute.}
The 11 public models use their released Cityscapes checkpoints (\cref{tab:models}). The three mixture-of-experts
models and the four land-cover models were trained by us. All datasets are used under their research licences. Collecting the model outputs takes a few hours on a single GPU and training a land-cover model one to three hours. Every analysis then runs on a CPU from the stored outputs.

\paragraph{Randomness.}
Random draws are seeded from the names of the model, test set, budget and draw, so every number is reproduced
exactly.

\end{document}